\PassOptionsToPackage{capitalise}{cleveref}
\documentclass{sharpa}
\PassOptionsToPackage{table,dvipsnames}{xcolor}
\usepackage{amsmath,amsfonts,amssymb,amsthm,mathtools}
\ifPDFTeX\usepackage{newtxtt}\fi
\usepackage{colortbl}
\usepackage{xspace}
\usepackage{wrapfig}
\usepackage{adjustbox}
\usepackage{tabularx}
\usepackage{booktabs}
\usepackage{tikz}
\usepackage{enumitem}
\usepackage{silence}
\usepackage{multirow}
\usepackage{makecell}
\ifPDFTeX\usepackage{xfakebold}\fi
\usepackage{siunitx}

\usepackage{amsmath,amsfonts,bm}

\def\eqref#1{equation~\ref{#1}}

\def\1{\bm{1}}

\DeclareMathAlphabet{\mathsfit}{\encodingdefault}{\sfdefault}{m}{sl}
\SetMathAlphabet{\mathsfit}{bold}{\encodingdefault}{\sfdefault}{bx}{n}

\usepackage{parskip}
\usepackage{amsfonts,bm}
\usepackage{amsmath,amssymb,amsthm,mathtools}
\usepackage{xspace}
\usepackage{enumitem}
\usepackage{xpatch}
\usepackage{pgf,tikz}
\usetikzlibrary{positioning,matrix,patterns,arrows.meta,calc}
\usepackage{caption}
\usepackage{graphicx}
\usepackage{makecell}
\usepackage{multirow}
\definecolor{hanblue}{rgb}{0.27, 0.42, 0.81}
\definecolor{deepred}{HTML}{900C3F}
\definecolor{deepgreen}{HTML}{2F6960}
\definecolor{oursblue}{RGB}{0,114,178}
\definecolor{boxorange}{RGB}{213,94,0}
\definecolor{boxgreen}{RGB}{0,158,115}

\hypersetup{
    colorlinks=true,
    linkcolor=bscolor,
    urlcolor=bscolor,
    citecolor=bscolor,
    anchorcolor=bscolor}

\newtheoremstyle{sansserif}{3pt}{3pt}{\normalfont}{}{\sffamily\bfseries}{.}{ }{}
\theoremstyle{sansserif}

\newcommand{\ours}{MetHoR}
\newcommand{\boxill}{Box Illusion}
\newcommand{\twinbox}{TwinBox}
\newcommand{\califlow}{CaliFlow}

\newcommand{\MetHoRTableType}[3]{%
  \fontsize{#1}{#2}\selectfont
  \renewcommand{\arraystretch}{1}%
  \setlength{\tabcolsep}{#3pt}%
  \setlength{\aboverulesep}{.38ex}%
  \setlength{\belowrulesep}{.50ex}}
\newcommand{\BenchmarkTable}{\MetHoRTableType{9}{13.6}{1.05}}
\newcommand{\PairedTable}{\MetHoRTableType{9}{11.9}{1.55}}
\newcommand{\StandardTable}{\MetHoRTableType{9}{10.6}{2.6}}

\makeatletter
\patchcmd{\wrong@fontshape}{\@gobbletwo}{}{}{}
\makeatother
\let\cite\citep
\AtBeginEnvironment{tabular}{\let\cite\citeyearpar}
\AtBeginEnvironment{tabular*}{\let\cite\citeyearpar}

\renewcommand{\eqref}[1]{\textup{(\ref{#1})}}

\title{MetHoR: Metric Hand Motion Reconstruction \\ from Egocentric Videos}

\newcommand{\PaperAuthor}[3]{\appto\authorlist{#1\authorformat[#2]{#3}}}
\PaperAuthor{}{1,2}{Yiqing Wang}
\PaperAuthor{\sffamily, }{1,2}{Congsheng Xu}
\PaperAuthor{\sffamily, }{2}{Dongping Chen}
\PaperAuthor{\sffamily, }{1,2}{Yi Yang}
\PaperAuthor{\\[3.5pt]}{2}{Ziheng Xi}
\PaperAuthor{\sffamily, }{2}{Xiangcheng Liu}
\PaperAuthor{\sffamily, }{2}{Wei Xiao}
\PaperAuthor{\sffamily, }{1,2}{Mingzhe Ye}
\PaperAuthor{\sffamily, }{2}{Wenchao Yue}
\PaperAuthor{\\[3.5pt]}{2}{Qi Zhang}
\PaperAuthor{\sffamily, }{2}{Zhisheng Zheng}
\PaperAuthor{\sffamily, }{2}{Haonan Wang}
\PaperAuthor{\sffamily, }{1}{Xiaokang Yang}
\PaperAuthor{\sffamily, }{1}{Zhijie Deng}
\PaperAuthor{\sffamily, }{1}{Yao Mu}

\affiliation[1]{Shanghai Jiao Tong University}
\affiliation[2]{Sharpa Robotics}

\abstract{\noindent\ignorespaces Egocentric video provides human demonstrations for learning dexterous manipulation at scale.
As hands enter or leave the frame, partial visibility can bias 3D hand position estimates.
Across seven splits, an average of 27\% of annotated hand-frames have at least one joint outside the image, and within HOT3D tracks, median wrist depth error for two leading methods roughly doubles as visibility drops from all joints to fewer than half.
We introduce \ours{} to recover metric hand motion through these transitions.
To counter the \emph{\boxill{}}, where changing the crop shifts the estimated wrist depth, \twinbox{} pairs two crops of a truncated hand with one complete 3D target.
To refine poses and fill gaps in world space, we train \califlow{} on trajectories with errors and dropouts that increase with truncation.
With ground-truth boxes, \ours{} achieves the lowest wrist translation error on five benchmarks.
On ground-truth right-hand tracks in unseen H2O, \ours{} cuts world-space joint error (W-MPJPE) by 58\%, from HaWoR's 37.4 to 15.7\,mm.
}

\newcommand{\MetHoRProjectURL}{https://yeezie6.github.io/MetHoR/}
\metadata[Project Page]{\href{\MetHoRProjectURL}{\sffamily\MetHoRProjectURL}}
\correspondence{\email{muyao@sjtu.edu.cn}, \email{zhijied@sjtu.edu.cn}}

\renewcommand{\titlelogo}{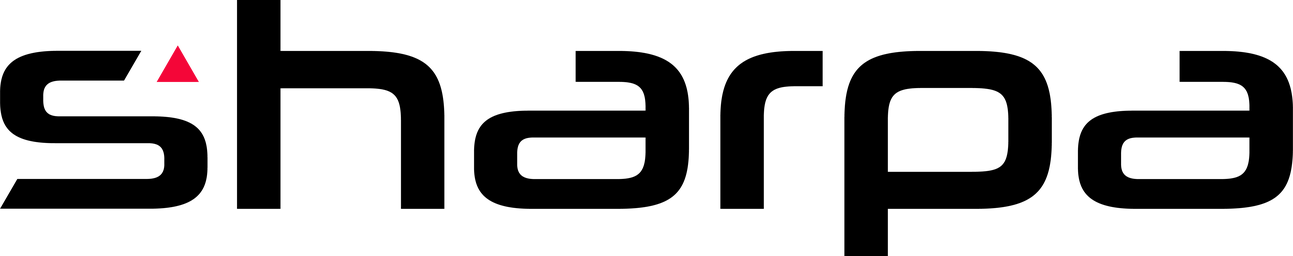}
\renewcommand{\titlelogowidth}{2.6cm}
\renewcommand{\titlelogoraise}{-3pt}

\begin{document}

\maketitle
\begin{figure}[!t]
\centering
\includegraphics[width=\linewidth]{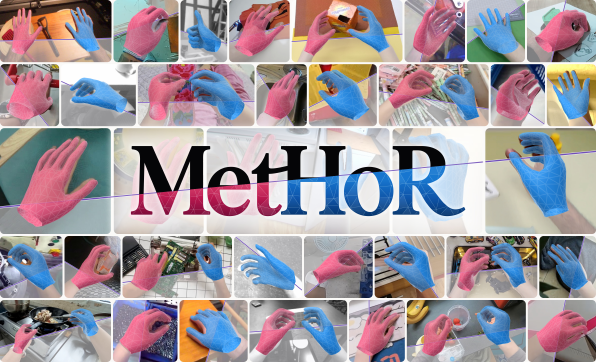}\par
\caption{\textbf{\ours{} reconstructs complete 3D hands from partial views.} These examples from 13 datasets show left (pink) and right (blue) hands extending beyond synthetic image borders.}
\label{fig:gallery}
\end{figure}

\section{Introduction}
\label{sec:intro}
Egocentric human video increasingly supplies hand-action supervision for dexterous manipulation policies~\cite{kareer2025egomimic,li2025vitra,li2026shape,egoscale,beingbeyond2026beingh05}, and virtual reality relies on the same signal for embodied interaction~\cite{han2022umetrack}. Turning first-person footage into actionable supervision requires more than plausible finger articulation, because both hands must be placed at accurate metric 3D positions in camera and world coordinates.

Most egocentric headsets, including both devices in HOT3D~\cite{banerjee2025hot3d}, record through wide-angle fisheye lenses. Pretrained hand detectors, video segmenters such as SAM~3.1~\cite{sam3}, mesh regressors such as HaMeR~\cite{pavlakos2024hamer} and WiLoR~\cite{potamias2025wilor}, and visual odometry models~\cite{li2025megasam} expect perspective images, so pipelines rectify fisheye recordings onto pinhole frames before reconstructing the hands~\cite{zhang2025hawor}. On HOT3D Aria, the share of fully visible hands drops from 82\% in the raw fisheye frames to 20\% after rectification to a $60^\circ$ field of view.

Is the hand moving away or moving out of view? When the entire hand is in view, its apparent size helps estimate its distance from the camera. At the image border, the visible part can shrink even at a fixed distance. \Cref{fig:gallery} illustrates this ambiguity with synthetic borders. The faded regions show the pixels withheld from the network.

\begin{figure}[!t]
\centering
\captionsetup{skip=4pt,font={small,color=sharpablack}}
\includegraphics[trim=9bp 8bp 10.5bp 8bp,clip,width=\textwidth]{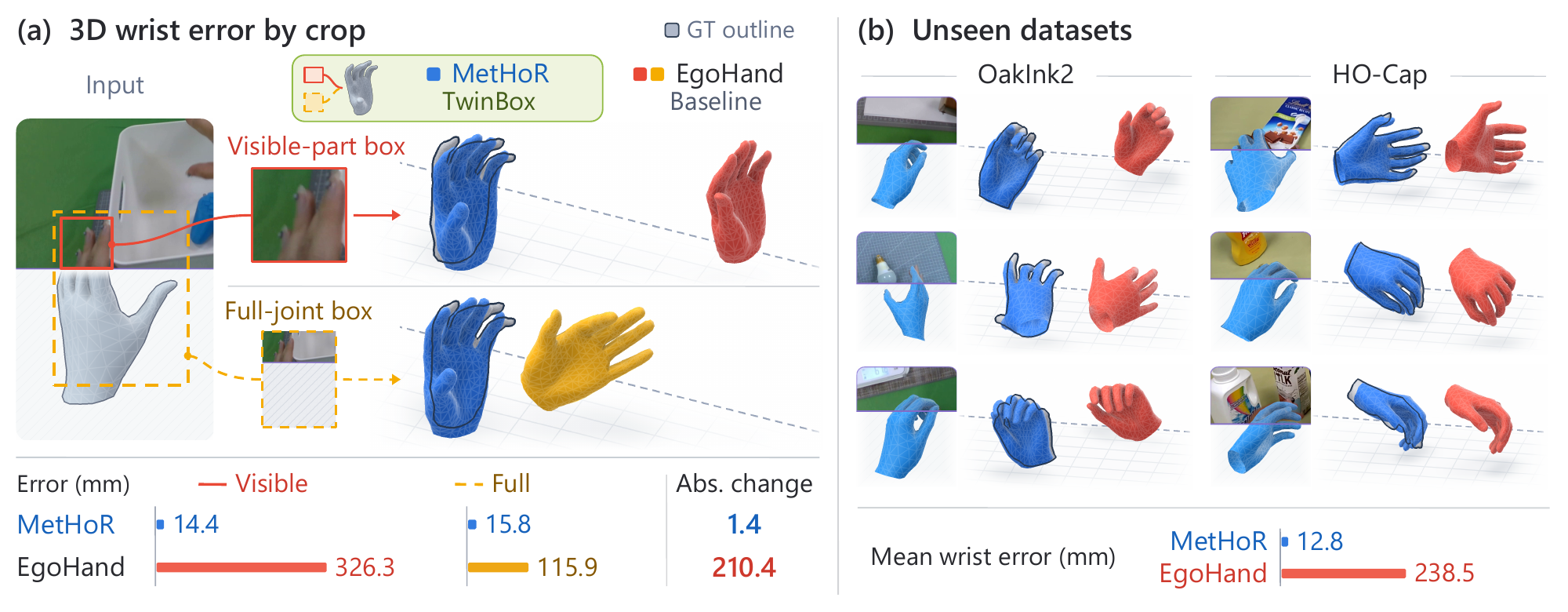}
\caption{\emph{The \boxill{}.} (a)~Only the crop changes. Hatching marks the area outside the image. (b)~Both methods use the same visible-part box and viewpoint. Means cover six selected examples before refinement.}
\label{fig:teaser}
\par\vspace{13pt}
\input{fig/rev2_stats_handpos}
\par\vspace{5pt}
\end{figure}

\newpage
For crop-based models, the choice of bounding box can amplify this ambiguity. A detector may miss a hand at the border or return a tight box around its visible part~\cite{zhang2025hawor,egohand}. A regressor trained on complete hands can interpret a smaller box as evidence that the hand is farther away. In \cref{fig:teaser}a, we vary only the crop around a single OakInk2 hand. Tightening the box from all projected joints to the visible pixels increases EgoHand's wrist error by 210.4\,mm, while the error for \ours{} changes by 1.4\,mm. We call this sensitivity of estimated wrist distance to crop choice the \emph{\boxill{}}. On three unseen datasets, switching boxes shifts mean wrist range bias by up to 53.5 percentage points for existing regressors and at most 4.0 points for \ours{}.

At least one joint falls outside the image in 27\% of annotated hand-frames across the seven equally weighted splits in \cref{fig:handpos}a. This fraction reaches roughly half on OakInk2~\cite{zhan2024oakink2} and \mbox{HO-Cap}~\cite{wang2025hocap}. In these cases, the median number of visible joints is seven out of 21.

Across both HOT3D splits, median absolute wrist depth error along the optical axis roughly doubles for HaWoR~\cite{zhang2025hawor} and the full-frame model MINT~\cite{mint} as visibility within a track drops from all joints to fewer than half. Such errors can distort the trajectories used to train dexterous manipulation policies, a particular concern for long-tail interactions with few egocentric demonstrations.

When the hand leaves the frame, motion completion relies on these partial views. We find 188 intervals in HOT3D clips during which no joint of a hand is in frame, with at least one joint in frame on each side. In 82\% of these gaps, the two adjacent frames each contain at most five joints of that hand.

We introduce \ours{} (\textbf{Met}ric \textbf{H}and m\textbf{o}tion \textbf{R}econstruction from Egocentric Videos) to handle partial views and gaps in a track. Video segmentation~\cite{sam3} recovers hands missed by the detector. In the final training stage, \twinbox{} pairs two crops of each naturally truncated hand with one complete 3D target, including joints outside the image. Inference uses a single crop.

\newpage
Foreground-masked visual odometry~\cite{li2025megasam,wang2025moge2} lifts both hands into a shared world frame. Our conditional rectified-flow~\cite{liu2023flow,lipman2023flow} model, \califlow{}, learns to refine the poses around gaps and recover missing motion from trajectories corrupted with temporally correlated errors and dropouts that increase with truncation.

Standard crop jitter~\cite{pavlakos2024hamer,rockwell2020full} leaves depth estimates sensitive to framing. HaWoR~\cite{zhang2025hawor} trains its infiller on clean trajectories with masked segments, yet errors in real tracks often grow near gaps. With fixed boxes and intrinsics, \ours{} has the lowest wrist error on five benchmarks. With boxes spanning all joints, our lead more than triples at 10\% visibility.

On unseen H2O~\cite{kwon2021h2o}, \ours{} lowers right-hand W-MPJPE from HaWoR's 37.4 to 15.7\,mm on ground-truth tracks. With shared odometry and temporal processing, the gain is 13.2\,mm.

\textbf{Depth at the image border.} \Cref{sec:analysis} explains how a tighter crop can shift the wrist along the viewing ray while the fingers still align with the image.

\textbf{Supervision across crops.} In \cref{sec:boxes}, \twinbox{} pairs a box around the visible pixels with one spanning all projected joints. Both crops share the same 3D target.

\textbf{Motion through gaps.} In \cref{sec:prior}, we train \califlow{} to correct unreliable poses on either side of a gap and reconstruct the motion between them.
\clearpage

\section{Related Work}
\label{sec:related}

\subsection{Monocular Hand Reconstruction}
Parametric hand and body models including MANO~\cite{romero2017mano}, MHR~\cite{ferguson2025mhr}, and SOMA~\cite{saito2026soma} underpin modern 3D articulated mesh recovery~\cite{wang2026arthoi}. Crop-based vision transformers such as HaMeR~\cite{pavlakos2024hamer}, WiLoR~\cite{potamias2025wilor}, and SAM~3D Body~\cite{sam3dbody} recover accurate finger articulation from detected hand boxes, while preserving metric crop-to-camera geometry requires bounding-box conditioning~\cite{li2022cliff}, intrinsics-aware encodings~\cite{prakash2024wildhands}, or perspective crop rectification~\cite{yu2021pcl,han2022umetrack}. EgoHand~\cite{egohand} augments camera-aware crop features with a 2D joint branch that refines lateral wrist placement while retaining crop-predicted depth. Prior work addresses partial visibility via synthetic crop cuts~\cite{rockwell2020full} or isotropic box jitter~\cite{pavlakos2024hamer}, yet symmetric perturbations leave metric depth coupled to the test-time box convention under border truncation. \ours{} instead trains on real truncated hands with complete-hand 3D targets under paired \twinbox{} crops.

\subsection{Temporal and World-Space Hand Motion}
World-space hand reconstruction combines per-frame estimation with visual odometry and temporal completion. HaWoR~\cite{zhang2025hawor} pairs temporal crop regression with DROID-SLAM~\cite{teed2021droid}, metric depth scaling, and an infiller trained on masked segments of clean motion, while Dyn-HaMR~\cite{yu2025dynhamr} optimizes world trajectories with multi-stage priors, and combining MegaSaM~\cite{li2025megasam} with MoGe-2~\cite{wang2025moge2} strengthens dynamic camera tracking. Generative motion priors~\cite{rempe2021humor,zhang2024rohm,lv2024himo} and recent hand models handle uncertainty via flow matching~\cite{handflow,stablehand}, video diffusion~\cite{vidihand,aceegohand}, or joint 2D--3D generation~\cite{johan}, whereas feed-forward video networks regress hands directly from full frames~\cite{mint,infinihand,egofound3r,vjepahand}. Unlike infillers trained on clean gap boundaries, \califlow{} refines lifted world trajectories using residual rectified flow trained on truncation-scaled errors and contiguous dropouts.

\subsection{Egocentric Data and Robot Manipulation}
Egocentric human video increasingly supervises dexterous visuomotor and vision-language-action policies~\citetext{\citealp{kareer2025egomimic,li2025vitra,hoque2025egodex,egoscale,li2026cotraining,jin2026sala}; cf.~\citealp{ye2026memttt,he2026witac,xi2026tactohand,xpolicylab2026}}, demanding accurate metric 3D wrist trajectories across wide reaching motions. Multi-view studio benchmarks~\cite{kwon2021h2o,fan2023arctic,zhan2024oakink2,banerjee2025hot3d,wang2025hocap,rim2026show3d,xi2026egoemg} provide ground-truth 3D evaluation, while larger corpora expand visual diversity through multi-camera capture or automated labeling~\cite{pavlakos2024hamer,li2025vitra,mint,egohand,genhumanego}. Complementing dataset scaling, we show that complete-3D truncation supervision and truncation-calibrated temporal refinement substantially improve zero-shot metric localization and 1\,s manipulation trajectories.

\section{Method}
\label{sec:method}
\begin{figure}[!htbp]
\centering
\includegraphics[width=\textwidth]{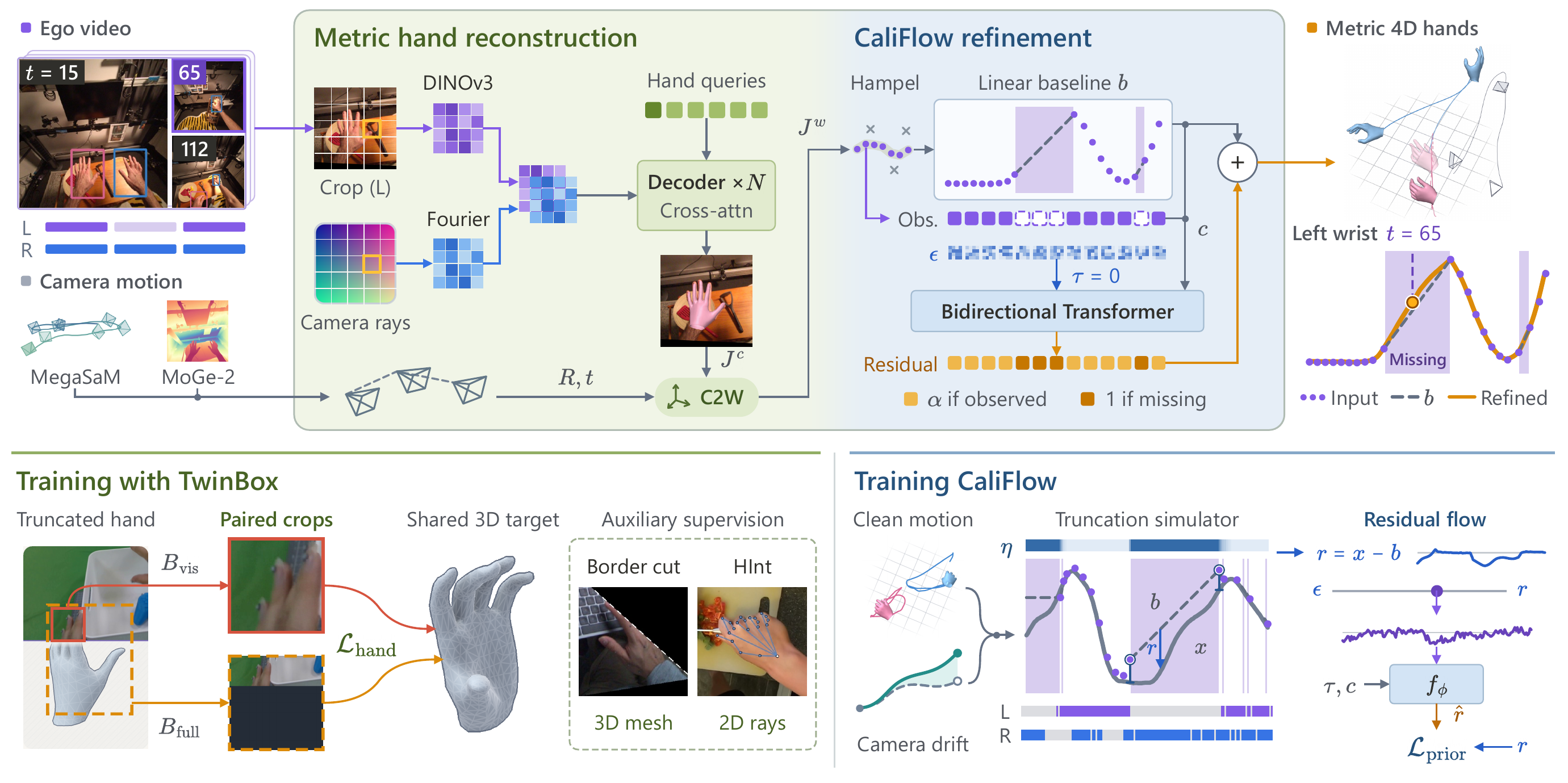}
\caption{\textbf{How \ours{} reconstructs a hand trajectory.} \textbf{Top.} At inference, one crop per observed hand yields a camera-frame mesh. Camera-to-world poses (C2W) place both hands in a common frame, where \califlow{} refines the tracks and fills gaps. The HOT3D example uses ground-truth boxes. \textbf{Bottom.} \twinbox{} pairs two crops with one complete 3D target, illustrated on held-out OakInk2. The \califlow{} simulator increases noise and dropout rates as fewer joints remain visible.}
\label{fig:system}
\end{figure}

Given a monocular egocentric RGB video $\mathcal{I} = (I_1, \dots, I_T)$ and known pinhole intrinsics $\{K_t\}_{t=1}^T$, \ours{} reconstructs metric 3D MANO~\cite{romero2017mano} meshes $\{V_t^c\}_{t=1}^T$ and 21-joint trajectories $\{J_t^c\}_{t=1}^T$ of both hands in camera coordinates, together with globally consistent metric trajectories $\{V_t^w, J_t^w\}_{t=1}^T$ in a shared world frame. Wide-angle fisheye recordings are first rectified onto virtual pinhole frames~\cite{zhang2025hawor} so pretrained detection, segmentation, mesh regression, and odometry models operate in their native perspective domain. \Cref{fig:handpos}b shows how the field of view affects visibility. Among hands missing at least one joint in the standard HOT3D Aria perspective view, only 26.8\% have all joints visible in the raw fisheye image. Stabilizing the virtual camera barely changes this fraction.

\paragraph{Overview of \ours{}.}
As shown in \cref{fig:system}, we track each hand and reconstruct it from a single rectified crop per observed frame. Training with \twinbox{} makes depth estimates consistent across different crops of a truncated hand. We use metric camera poses to lift the joints into a shared world frame, where \califlow{} corrects drift and fills gaps as hands leave the frame.

\subsection{Geometry of the \boxill{}}
\label{sec:analysis}
Consider an approximately fronto-parallel hand segment of physical length $S$ at metric depth $z$ under focal length $f$, projecting to image extent $u$:
\begin{equation}
z \approx \frac{f S}{u}.
\label{eq:pinhole}
\end{equation}
A crop regressor resamples a 2D bounding box $B$ of side length $b_{\text{box}}$ to fixed resolution, observing normalized extent $\tilde{u} = u / b_{\text{box}}$ alongside focal-normalized box coordinates $(c_x/f, c_y/f, b_{\text{box}}/f)$~\cite{li2022cliff}. Recovering $z$ therefore requires inferring what physical span $S$ of the hand occupies $b_{\text{box}}$.

A \emph{visible-part box} $B_{\text{vis}}$ encloses the hand pixels in the image, whereas a \emph{full-joint box} $B_{\text{full}}$ spans all 21 projected joints. For a fully visible hand, these boxes have similar extents up to padding. A regressor can then learn to associate a smaller $b_{\text{box}}$ with a larger $z$. At the border, $b_{\text{vis}}$ can shrink while $b_{\text{full}}$ and the true wrist depth remain fixed. The tighter crop increases $\tilde{u}$ and decreases $b_{\text{box}}/f$. A model relying on box size can therefore move the wrist along the viewing ray even when projected fingers still align with the image (\cref{fig:teaser}a). Symmetric padding changes scale but leaves the crop center offset from the missing anatomy. We compare padding, scale jitter and paired crops in \cref{sec:exp_ablation}.

\subsection{Camera-Frame Reconstruction with \twinbox{}}
\label{sec:boxes}
\paragraph{Recall-oriented detection and masklet completion.}
\label{sec:frontend}
Online trackers discard low-confidence detections when only a few fingers remain in view. We retain per-frame WiLoR~\cite{potamias2025wilor} detections down to a relaxed threshold, link boxes per handedness by IoU, prune low-peak spurious tracklets, bridge short drops linearly, and complete remaining partial-hand intervals using SAM~3.1~\cite{sam3} video hand masklets mapped into the detector's box convention.

\paragraph{Metric hand reconstruction.}
To remove peripheral perspective foreshortening~\cite{yu2021pcl}, we rotate a virtual pinhole camera by $R_{\text{crop}} \in \mathrm{SO}(3)$ toward each box center to warp an undistorted square crop, with left hands mirrored into a canonical right-hand space. We initialize the network from SAM~3D Body~\cite{sam3dbody} and fuse features from a partially frozen DINOv3~\cite{simeoni2025dinov3} backbone with Fourier encodings of camera rays. CLIFF box features~\cite{li2022cliff} condition the initial pose token. In each of the $N=6$ decoder blocks, cross-attention takes queries $Q$ from the hand tokens and keys $K$ and values $V$ from the fused features. Regression heads predict MHR~\cite{ferguson2025mhr} pose, shape, and metric translation, which are mapped barycentrically to MANO vertices and 21 joints, rotated back via $R_{\text{crop}}^{\top}$, and fitted to MANO parameters per frame.

\paragraph{Complete-3D truncation supervision with \twinbox{}.}
For each training image with a naturally truncated hand, \twinbox{} extracts two crops using the visible-part box $B_{\text{vis}}$ and the full-joint box $B_{\text{full}}$. We supervise both predictions with the same complete mesh and joints $(V^c, J^c)$ in the source camera frame, including the parts outside the image. Seeing identical visible fingers at two distinct crop scales and centers while the target 3D wrist $J_0^c$ remains fixed prevents box extent from acting as a depth shortcut, forcing range inference from hand anatomy, foreshortening, and calibrated rays. Alongside synthetic straight-line border cuts on complete hands and 2D ray supervision from HInt~\cite{pavlakos2024hamer}, we minimize
\begin{equation}
\mathcal{L}_{\text{hand}} = \mathcal{L}_{\text{rel\_vert}} + \mathcal{L}_{\text{rel\_joint}} + \lambda_{\text{abs}}\mathcal{L}_{\text{abs}} + \mathcal{L}_{\text{proj}},
\label{eq:lhand}
\end{equation}
which combines metric $L_1$ losses on wrist-relative vertices, wrist-relative 3D joints, and absolute camera-frame wrist position $J_0^c$ with a clamped box-normalized $L_1$ 2D reprojection loss $\mathcal{L}_{\text{proj}}$.

\subsection{World-Space Motion Refinement with \califlow{}}
\label{sec:prior}
\paragraph{Foreground-masked metric world lifting.}
\label{sec:lifting}
Because moving hands violate static-scene epipolar constraints, we mask foreground hand pixels before estimating 6-DoF camera poses $(R_t, t_t)$ with MegaSaM~\cite{li2025megasam} and anchor metric translation scale on static background geometry from MoGe-2~\cite{wang2025moge2}, lifting camera-frame joints directly into world space via $J_t^w = R_t J_t^c + t_t$.

\paragraph{Windowed residual rectified flow.}
Severe truncation near frame exits elevates per-frame variance, while out-of-view gaps lack detections altogether. Over sliding windows expressed in each window's initial camera frame $C_0$, let $b$ denote the lifted bilateral trajectory with missing segments linearly interpolated, and let $r = x - b$ denote the normalized residual to clean motion $x$. We train a bidirectional Transformer $f_\phi$ via rectified flow~\cite{liu2023flow,lipman2023flow}. For noise $\epsilon \sim \mathcal{N}(0, I)$ and time $\tau \in [0, 1]$, we form a noisy residual $r_\tau$ and predict the clean residual $r$ as follows.
\begin{equation}
r_\tau = \tau r + (1 - \tau)\epsilon, \qquad \hat{r} = f_\phi(r_\tau, \tau, c),
\label{eq:flow}
\end{equation}
where per-frame context $c$ concatenates corrupted $C_0$ joints, camera-frame wrists, the in-image joint fraction, detection flags, relative camera poses in $C_0$, and $b$.

\paragraph{Truncation-calibrated observation simulator and inference.}
Unlike infillers trained by masking clean motion~\cite{zhang2025hawor}, \califlow{} is trained on clean 3D trajectories corrupted online to match degraded gap boundaries. Given out-of-frame joint fraction $\eta(t) \in [0, 1]$, each error channel $k$ (wrist range, wrist translation, orientation, and finger articulation) injects
\begin{equation}
e_k(t) = m_k(t)\bigl(\beta_k + s_k^{\mathrm{ar}} z_k(t) + s_k^{\mathrm{w}} w_k(t)\bigr), \qquad m_k(t) = \ell + \ell_t a_k \eta(t)^{\gamma_k},
\label{eq:simulator}
\end{equation}
combining per-window bias $\beta_k$, unit-variance $\mathrm{AR}(1)$ drift $z_k(t)$ ($\rho = 0.95$), white noise $w_k(t)$, and log-normal scales $(\ell, \ell_t)$, alongside $\eta(t)$-scaled contiguous dropouts, heavy-tailed spikes, and camera drift. Training includes $\tau = 0$ samples for single-step inference under
\begin{equation}
\mathcal{L}_{\text{prior}} = \|\hat{r} - r\|_2^2 + \lambda_{j}\mathcal{L}_{\text{joint}} + \lambda_{v}\mathcal{L}_{\text{vel}},
\label{eq:lprior}
\end{equation}
with metric $L_1$ joint and velocity losses in $C_0$. At inference, a Hampel filter masks isolated wrist spikes before we interpolate the baseline $b$. We predict $\hat{r}$ in a single step at $\tau=0$ and blend predictions across overlapping windows. The refined trajectory is $b+w\hat{r}$, with $w=\alpha$ on observed frames and $w=1$ in gaps. We apply MANO registration and Whittaker smoothing to observed frames and use linearly ramped offsets to align completed segments with their boundaries.

\section{Experiments}
\label{sec:experiments}
\begin{table}[!htbp]
\centering\small
\caption{\textbf{Camera-frame errors} (mm, $\downarrow$). Trunc.\ reports RTE for SHOW3D hands below 50\% visibility. We score MINT only on detected hands. Each column marks the \textbf{best} and \underline{second-best} results.}
\label{tab:main}
\BenchmarkTable
\begin{adjustbox}{width=\linewidth}
\begin{tabular*}{1.56\linewidth}{@{\extracolsep{\fill}}l cccc@{\hskip 7pt}cccc@{\hskip 7pt}cccc@{\hskip 7pt}cccc@{\hskip 7pt}ccccc@{}}
\toprule
& \multicolumn{4}{c}{HOT3D Aria} & \multicolumn{4}{c}{ARCTIC} & \multicolumn{4}{c}{H2O} & \multicolumn{4}{c}{OakInk2} & \multicolumn{5}{c}{SHOW3D} \\
\cmidrule(lr){2-5}\cmidrule(lr){6-9}\cmidrule(lr){10-13}\cmidrule(lr){14-17}\cmidrule(lr){18-22}
Method & MPJPE & PA & RTE & MRRPE & MPJPE & PA & RTE & MRRPE & MPJPE & PA & RTE & MRRPE & MPJPE & PA & RTE & MRRPE & MPJPE & PA & RTE & MRRPE & Trunc. \\
\midrule
MINT (box-free) & 20.35 & 8.25 & 59.20 & 86.34 & 31.78 & 9.74 & 103.59 & 59.66 & 18.46 & 6.81 & 215.29 & 61.93 & 23.33 & 8.59 & 155.74 & 60.18 & 32.92 & 10.63 & 79.83 & 119.06 & -- \\
\midrule
HaMeR (native) & 57.87 & 9.21 & 56.21 & 68.58 & 25.73 & 9.62 & 49.48 & 56.06 & -- & -- & -- & -- & 25.84 & 7.87 & 69.91 & 52.61 & -- & -- & -- & -- & -- \\
HaMeR (rect.) & 21.83 & 9.31 & 64.24 & 72.30 & 24.30 & 9.55 & 50.97 & 59.41 & 14.93 & 5.69 & 30.46 & 35.17 & 19.37 & 7.76 & 72.50 & 56.78 & 17.07 & 7.95 & 32.27 & 37.98 & 143.31 \\
WiLoR (native) & 13.08 & 6.36 & 53.59 & 54.77 & \textbf{15.77} & \underline{6.70} & 39.40 & 54.57 & -- & -- & -- & -- & 22.47 & 7.84 & 72.37 & 49.99 & -- & -- & -- & -- & -- \\
WiLoR (rect.) & 36.15 & 6.38 & 50.28 & 48.95 & 26.74 & \textbf{6.65} & 40.05 & 54.65 & 12.13 & \underline{5.16} & 22.87 & 30.94 & 22.00 & 7.73 & 75.55 & 54.02 & 15.66 & \underline{7.34} & 37.57 & 39.88 & 101.27 \\
HaWoR & \underline{9.56} & \underline{5.61} & \underline{11.58} & \underline{16.89} & 25.73 & 7.76 & 34.14 & 46.08 & 14.82 & 6.35 & 34.99 & 44.83 & 21.27 & 8.47 & \underline{50.24} & 51.22 & 17.42 & 7.49 & 31.48 & 35.34 & \underline{60.38} \\
SAM 3D Body & 21.82 & 8.24 & 43.62 & 50.35 & 20.53 & 8.46 & \underline{24.07} & \underline{29.97} & \underline{10.21} & \textbf{5.01} & 18.68 & 24.65 & 15.82 & 8.22 & 59.81 & 41.88 & 16.63 & 7.91 & 25.35 & 28.75 & 151.05 \\
EgoHand & 18.48 & 8.24 & 36.74 & 41.12 & \underline{17.22} & 8.16 & 46.44 & 36.25 & 10.95 & 5.45 & \underline{16.82} & \underline{18.68} & \underline{14.68} & \textbf{7.56} & 52.62 & \underline{36.04} & \underline{15.17} & 7.58 & \underline{22.85} & \underline{26.25} & 82.75 \\
\midrule
\textbf{\ours{}} & \textbf{7.47} & \textbf{4.46} & \textbf{9.09} & \textbf{12.68} & 19.19 & 8.30 & \textbf{21.48} & \textbf{28.02} & \textbf{9.87} & 5.66 & \textbf{13.08} & \textbf{16.33} & \textbf{14.36} & \underline{7.63} & \textbf{41.74} & \textbf{33.07} & \textbf{14.34} & \textbf{7.28} & \textbf{14.67} & \textbf{17.64} & \textbf{49.38} \\
\bottomrule
\end{tabular*}
\end{adjustbox}
\end{table}

We hold out H2O~\cite{kwon2021h2o}, OakInk2~\cite{zhan2024oakink2}, SHOW3D~\cite{rim2026show3d} and HO-Cap~\cite{wang2025hocap} from training. WiLoR and HaWoR train on ARCTIC~\cite{fan2023arctic}. We use ARCTIC only for \califlow{}. On HOT3D~\cite{banerjee2025hot3d}, WiLoR, HaWoR and \ours{} train and test on disjoint recordings with overlapping subjects.

\paragraph{Camera-frame protocol.}
For each frame, we expand the box around all 21 projected joints by 20\% and clip it to the image. Box-based methods share these ground-truth boxes, true intrinsics $K$ and rectified crops. We also test HaMeR~\cite{pavlakos2024hamer} and WiLoR~\cite{potamias2025wilor} on native HOT3D Aria, ARCTIC and OakInk2 crops. Metrics cover wrist-relative joint error (MPJPE), Procrustes-aligned error (PA), wrist translation error (RTE) and relative wrist error between hands (MRRPE). MINT~\cite{mint} predicts $K$ from full frames. It detects at least 93.9\% of hands per benchmark but only 51\% of truncated SHOW3D hands. We therefore omit its 138.7\,mm RTE on this subset from the comparison.

\paragraph{Video protocol and training.}
On ground-truth right-hand tracks, we follow HaWoR~\cite{zhang2025hawor} and align the first two frames (W-MPJPE) or all 100 frames (WA-MPJPE) by a similarity transform. We train the hand network on HOT3D, Gen-HumanEgo~\cite{genhumanego} and HInt~\cite{pavlakos2024hamer}. \califlow{} uses HOT3D, ARCTIC, Gen-HumanEgo, TACO~\cite{liu2024taco} and GigaHands~\cite{fu2025gigahands}.

\begin{figure}[!htbp]
\centering
\includegraphics[width=\linewidth]{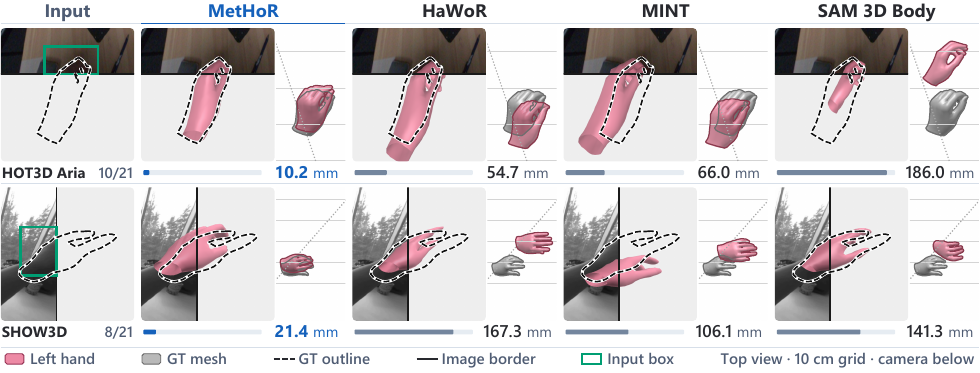}
\caption{\textbf{Wrist localization at the image border.} The input labels count visible joints. Bars show camera-frame wrist error for each example on a common 200\,mm scale. Box-based methods share boxes and intrinsics. HaWoR uses ground-truth tracks and MINT runs without boxes. We selected two frames with large differences between methods.}
\label{fig:qual_border}
\end{figure}

\subsection{Camera-Frame Reconstruction}
\label{sec:exp_single}
\begin{figure}[!htb]
\centering
\includegraphics[width=\linewidth]{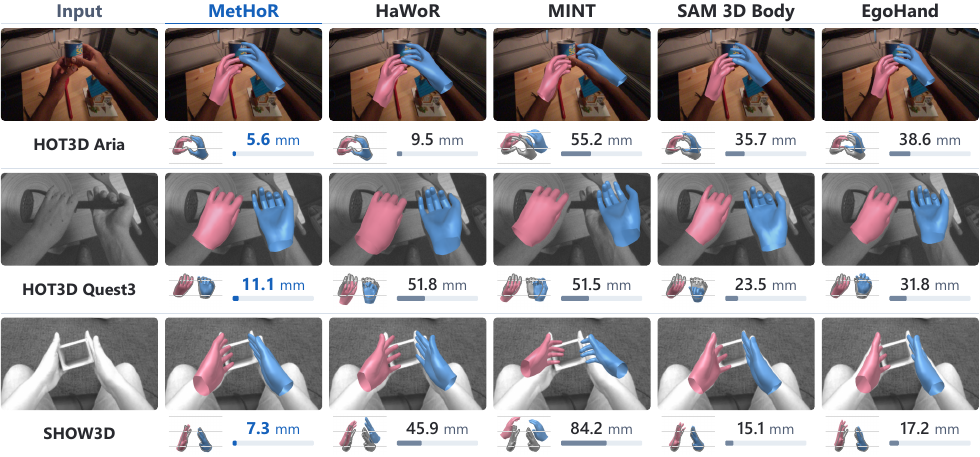}
\caption{\textbf{Similar image overlays can hide different wrist depths.} For each selected frame, the top view beneath the overlay compares predicted left (pink) and right (blue) hands with ground truth (grey). The camera is below the hands. We fit meshes to each method's joints for display and use the inputs in \cref{fig:qual_border}. Bars show mean wrist error over both hands on a 150\,mm scale.}
\label{fig:qual_grid}
\end{figure}

\paragraph{Metric wrist localization.}
Across the five benchmarks in \cref{tab:main}, \ours{} achieves the lowest RTE. On the four held out from hand-network training, mean RTE is 22.74\,mm for \ours{} and 34.68\,mm for EgoHand~\cite{egohand}. Relative to HaWoR, the strongest baseline on both splits, RTE falls from 50.24 to 41.74\,mm on OakInk2 and from 60.38 to 49.38\,mm on truncated SHOW3D hands. Rectification lowers MPJPE but raises RTE for both HaMeR and WiLoR on OakInk2. On the frames where all seven methods recover both hands, the MRRPE winner changes only on ARCTIC. SAM~3D Body leads on this subset, as detailed in \cref{sec:supp_protocol}. We also obtain the lowest RTE on HO-Cap. On TACO, RTE falls from 52.60\,mm for EgoHand to 35.88\,mm for \ours{}.

\paragraph{Wrist depth under truncation.}
\begin{figure}[!htb]
\centering
\includegraphics[width=\linewidth]{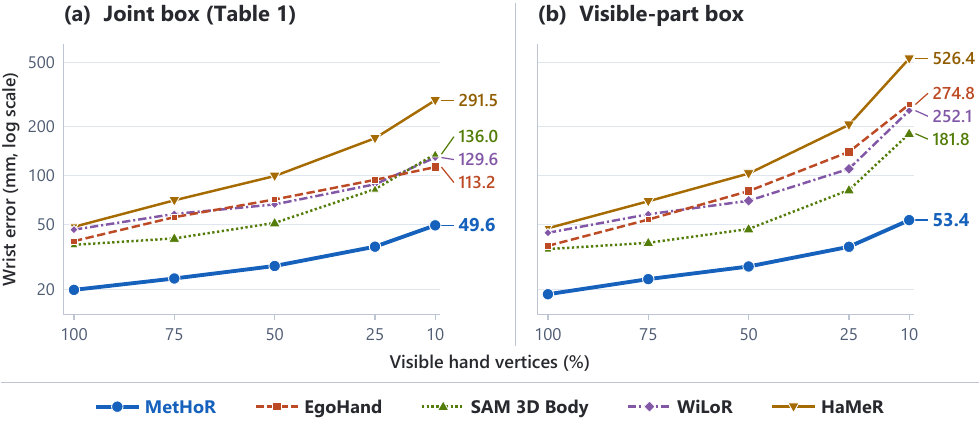}
\caption{\textbf{Wrist error under controlled truncation.} We move a straight border across initially visible hands from HOT3D, OakInk2, H2O and ARCTIC. Visibility is the percentage of hand vertices in view. All methods share intrinsics and rectified crops from \textbf{(a)}~the box spanning all projected joints or \textbf{(b)}~the tight visible-part box. Curves give camera-frame wrist error (RTE) on a log scale, weighting datasets equally. Labels mark 10\% visibility.}
\label{fig:trunc_curve}
\end{figure}

\Cref{fig:qual_border,fig:qual_grid} show how fingers can align in the image despite large depth errors. With 2 to 10 joints in frame on HOT3D Aria, median 3D wrist error is 19.1\,mm for \ours{}, 21.7\,mm for HaWoR, 81.0\,mm for MINT and 89.0\,mm for SAM~3D Body~\cite{sam3dbody}.

We measure median absolute wrist depth error per track on frames where HaWoR and MINT both predict the hand. With one to ten joints in view, the median across 280 tracks in 219 HOT3D clips is $2.11\times$ the full-view value for HaWoR and $1.87\times$ for MINT.

To isolate visibility, we move a synthetic border across the same hands at fixed intrinsics. With joint boxes (\cref{fig:trunc_curve}a), our lead grows from 17.7\,mm on uncut hands to 63.6\,mm at 10\% visibility. Switching to visible-part boxes (\cref{fig:trunc_curve}b) changes our mean RTE by at most 3.8\,mm.

\paragraph{Hand-network throughput.}
On one H20 at batch size 32, \ours{} takes 19.87\,ms per bimanual frame and processes $3.6\times$ as many spatial tokens per second as EgoHand. Our DINOv2~\cite{oquab2024dinov2} students take 9.85\,ms (Lite-L) and 4.39\,ms (Lite-B). Lite-L is within 0.1\,mm of the teacher's mean RTE on four held-out benchmarks.

\subsection{World-Space Reconstruction and End-to-End Evaluation}
\label{sec:exp_world}
\begin{table}[!htbp]
\begin{minipage}[t]{0.48\textwidth}
\centering\small
\caption{\textbf{World-space motion on HOT3D.} We report right-hand W-, WA- and PA-MPJPE (mm, $\downarrow$) over 100-frame windows. Parentheses give clip counts. We do not rank scores marked $^*$ because training and test recordings may overlap.}
\label{tab:world}
\PairedTable
\renewcommand{\arraystretch}{1.535}
\begin{adjustbox}{width=\linewidth}
\begin{tabular*}{1.18\linewidth}{@{\extracolsep{\fill}}l ccc ccc@{}}
\toprule
& \multicolumn{3}{c}{HOT3D Aria (348)} & \multicolumn{3}{c}{HOT3D Quest3 (26)} \\
\cmidrule(lr){2-4}\cmidrule(lr){5-7}
Method & W & WA & PA & W & WA & PA \\
\midrule
MINT~\cite{mint} & 100.4 & 36.8 & 8.14 & 102.5 & 37.5 & 9.34 \\
HandFlow~\cite{handflow} & 38.3$^*$ & 12.0$^*$ & 4.05$^*$ & 80.4 & 26.0 & 7.49 \\
ACE-Ego-Hand~\cite{aceegohand} & 47.3$^*$ & 17.4$^*$ & 5.36$^*$ & 64.6$^*$ & 20.5$^*$ & 8.93$^*$ \\
HaWoR~\cite{zhang2025hawor} & 35.1 & 11.7 & \underline{5.53} & 40.0 & 17.0 & \underline{7.14} \\
HaWoR + our VO & \underline{28.4} & \underline{11.0} & \underline{5.53} & \underline{38.3} & \underline{16.5} & \underline{7.14} \\
\midrule
\ours{} & \textbf{25.8} & \textbf{8.98} & \textbf{4.38} & \textbf{25.0} & \textbf{8.84} & \textbf{4.92} \\
\bottomrule
\end{tabular*}
\end{adjustbox}
\end{minipage}\hfill
\begin{minipage}[t]{0.49\textwidth}
\centering\small
\caption{\textbf{Unseen domains and end-to-end results.} (a) Ground-truth right-hand tracks. (b) Each method detects its own hands. Errors in mm. We do not rank scores marked $^*$ (known or possible HOT3D recording overlap) or $^\dagger$ (training on other ARCTIC subjects).}
\label{tab:e2e}
\PairedTable
\begin{adjustbox}{width=\linewidth}
\begin{tabular*}{1.27\linewidth}{@{\extracolsep{\fill}}l cccc@{}}
\toprule
(a) W-MPJPE $\downarrow$ & MINT & HaWoR & \shortstack{HaWoR + our\\VO and chain} & \ours{} \\
\midrule
H2O (46) & 52.3 & 37.4 & \underline{28.9} & \textbf{15.7} \\
OakInk2 (179) & 56.6 & 42.9 & \underline{34.5} & \textbf{25.0} \\
\midrule
(b) End to end & \multicolumn{3}{c}{HOT3D} & ARCTIC \\
\cmidrule(lr){2-4}\cmidrule(l){5-5}
Method & FAcc $\uparrow$ & MPJPE-p $\downarrow$ & 1\,s Action $\downarrow$ & MPJPE-p $\downarrow$ \\
\midrule
MINT~\cite{mint} & \underline{.938} & 28.90 & 89.1 & 30.8 \\
ACE-Ego-Hand~\cite{aceegohand} & .913$^*$ & 26.00$^*$ & -- & 15.6$^\dagger$ \\
HaWoR~\cite{zhang2025hawor} & .734 & 33.55 & 49.8 & -- \\
\midrule
\ours{}, detector & .876 & 16.70 & 25.1 & \underline{21.8} \\
+ SAM~3.1 fill & \textbf{.952} & \underline{11.59} & 22.0 & \textbf{20.0} \\
+ \califlow{} (gaps) & \textbf{.952} & \underline{11.59} & \underline{20.8} & -- \\
\ours{}, full & \textbf{.952} & \textbf{11.58} & \textbf{19.7} & -- \\
\bottomrule
\end{tabular*}
\end{adjustbox}
\end{minipage}
\end{table}

\paragraph{World trajectories on HOT3D.}
Averaged over the two HOT3D splits in \cref{tab:world}, W-MPJPE falls from 37.6\,mm for HaWoR to 25.4\,mm for \ours{}. For the \emph{HaWoR + our VO} variant and ACE-Ego-Hand, we supply camera poses from foreground-masked MegaSaM and MoGe-2. In a separate scale test on HOT3D Aria, we use unmasked odometry and ungated \califlow{} for \ours{}. Rigid alignment changes W-MPJPE by 0.1\,mm for \ours{} and 3.0\,mm for HaWoR.

\begin{figure}[!htb]
\centering
\includegraphics[width=\linewidth]{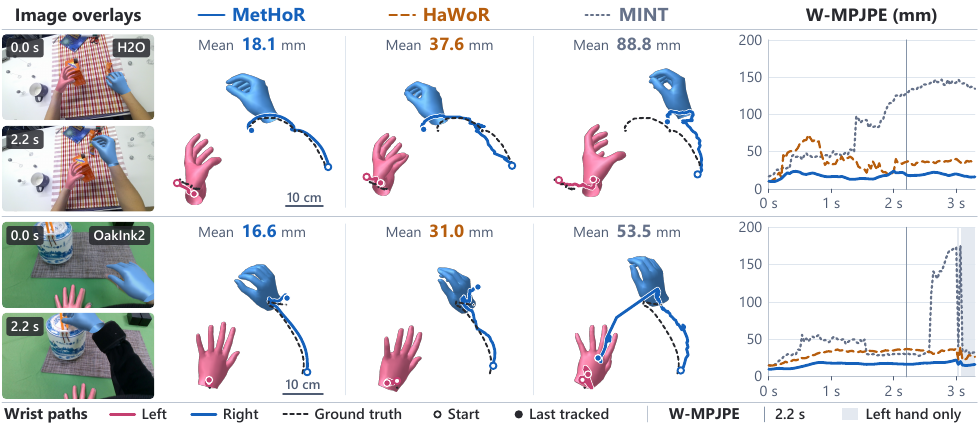}
\caption{\textbf{Bimanual wrist paths on unseen H2O and OakInk2.} For each dataset, we consider 100-frame windows with total ground-truth wrist travel at or above the median and show the one nearest the median W-MPJPE gain over HaWoR. A single $\mathrm{Sim}(3)$ per method aligns both hands on the first two frames. Overlays show \ours{}. Meshes and vertical lines mark 2.2\,s. Curves average tracked hands per frame, with shading where only the left hand is scored. Path labels average tracked hand-frames in each window. Dataset averages use right-hand tracks.}
\label{fig:world_unseen_main}
\end{figure}

\paragraph{Generalization to unseen datasets.}
With unmasked MegaSaM, \ours{} lowers W-MPJPE from HaWoR's 37.4 to 15.7\,mm on H2O and from 42.9 to 25.0\,mm on OakInk2. Both paired 95\% intervals exclude zero. To isolate the hand network in \cref{tab:e2e}, we fix the tracks, odometry and temporal processing. Our network still reduces the error by 13.2\,mm on H2O and 9.6\,mm on OakInk2. With ground-truth cameras and separate temporal pipelines, the gains are 13.7\,mm and 12.8\,mm, respectively. \Cref{fig:world_unseen_main} shows example wrist trajectories.

\paragraph{Shared tracks.}
On matched HOT3D Aria frames, our W-MPJPE lead over HaWoR is 7.9\,mm with ground-truth tracks, 22.4\,mm with HaWoR detections and 38.3\,mm with our tracks before SAM~3.1.

\paragraph{End-to-end reconstruction.}
Each system detects its own hands. We weight the two HOT3D splits equally. SAM~3.1 completion raises hand-presence accuracy (FAcc) from 0.876 to 0.952 and lowers joint error penalizing misses (MPJPE-p) from 16.70 to 11.59\,mm. At fixed coverage, \califlow{} gap filling lowers 1\,s Action MPJPE from 22.0 to 20.8\,mm. Refining observed poses brings it to 19.7\,mm and MPJPE-p to 11.58\,mm. We exclude \califlow{} on ARCTIC because its training included ARCTIC. \Cref{fig:case_barcode,fig:case_situ,fig:case_action} show placement, recall and motion.

\subsection{Ablation Studies}
\label{sec:exp_trunc}
\label{sec:exp_ablation}
\begin{table}[!htbp]
\centering\small
\caption{\textbf{Framing sensitivity on unseen truncated hands.} We report the signed shift in mean wrist range bias from visible-part to full-joint boxes, wrist translation error with SAM~3.1~\cite{sam3} mask boxes and WiLoR/HaWoR YOLO boxes, and the spread of range bias across nine box conventions. Bias measures are in percentage points. Bold marks the smallest absolute shift, error or spread. The controls start from the same Stage-2 checkpoint.}
\label{tab:boxes}
\StandardTable
\adjustbox{max width=\linewidth}{\begin{tabular}{l rrr ccc ccc ccc}
\toprule
& \multicolumn{3}{c}{Box shift: Vis.$\rightarrow$Full (pt)} & \multicolumn{3}{c}{SAM 3.1 mask box (mm, $\downarrow$)} & \multicolumn{3}{c}{YOLO detector box (mm, $\downarrow$)} & \multicolumn{3}{c}{9-conv.\ spread (pt, $\downarrow$)} \\
\cmidrule(lr){2-4}\cmidrule(lr){5-7}\cmidrule(lr){8-10}\cmidrule(lr){11-13}
Model & Oak. & HO. & SHOW. & Oak. & HO. & SHOW. & Oak. & HO. & SHOW. & Oak. & HO. & SHOW. \\
\midrule
WiLoR~\cite{potamias2025wilor} & $-36.1$ & $-26.4$ & $-53.5$ & 430.0 & 243.0 & 264.0 & 306.0 & 211.0 & 221.0 & 56.7 & 38.8 & 73.3 \\
HaMeR~\cite{pavlakos2024hamer} & $-42.9$ & $-22.5$ & $-42.9$ & 601.0 & 446.0 & 301.0 & 526.0 & 436.0 & 269.0 & 81.9 & 55.4 & 77.2 \\
SAM 3D Body~\cite{sam3dbody} & $+13.2$ & $-5.0$ & $-33.8$ & 232.0 & 173.0 & 285.0 & 203.0 & 166.0 & 253.0 & 43.3 & 26.7 & 71.3 \\
EgoHand~\cite{egohand} & $-36.8$ & $-33.3$ & $-52.7$ & 364.0 & 388.0 & 267.0 & 304.0 & 353.0 & 215.0 & 49.3 & 46.1 & 68.8 \\
\midrule
No real trunc.\ & -- & -- & -- & 79.9 & 63.1 & 77.2 & 81.2 & 61.9 & 72.3 & 10.5 & 9.59 & 18.9 \\
Full-joint only & -- & -- & -- & 98.3 & 84.0 & 85.9 & 98.9 & 81.2 & 78.3 & 10.9 & 10.7 & 20.6 \\
Visible-part only & $-5.2$ & $-5.0$ & $-10.8$ & 68.6 & 53.6 & \textbf{57.9} & 68.5 & 53.9 & \textbf{58.3} & 9.49 & 7.76 & 16.6 \\
Vis.\ + uniform jitter & $-3.5$ & $-4.8$ & $-9.6$ & -- & -- & -- & -- & -- & -- & \textbf{8.40} & 7.30 & \textbf{15.5} \\
Vis.\ + 4-side random pad & $-4.2$ & $-5.2$ & $-10.0$ & -- & -- & -- & -- & -- & -- & 8.50 & 7.20 & 15.9 \\
\ours{} (\twinbox{}) & $\mathbf{+1.2}$ & $\mathbf{+0.3}$ & $\mathbf{-4.0}$ & \textbf{66.8} & \textbf{53.4} & 61.4 & \textbf{68.1} & \textbf{53.5} & 60.1 & 9.18 & \textbf{7.07} & \textbf{15.5} \\
\bottomrule
\end{tabular}}
\end{table}

\begin{table}[!htbp]
\begin{minipage}[t]{0.50\textwidth}
\centering\small
\caption{\textbf{Hand network and odometry on HOT3D.} We vary one component at a time and report right-hand W- and WA-MPJPE (mm, $\downarrow$) on ground-truth tracks. All final-stage crop variants start from the same Stage-2 checkpoint.}
\label{tab:ablation}
\PairedTable
\begin{adjustbox}{width=\linewidth}
\begin{tabular*}{1.28\linewidth}{@{\extracolsep{\fill}}l cc cc@{}}
\toprule
& \multicolumn{2}{c}{HOT3D Aria} & \multicolumn{2}{c}{HOT3D Quest3} \\
\cmidrule(lr){2-3}\cmidrule(lr){4-5}
Configuration & W & WA & W & WA \\
\midrule
\multicolumn{5}{@{}l}{\textbf{Hand network} with MegaSaM, MoGe-2, infilling and smoothing} \\
HaWoR~\cite{zhang2025hawor} & 27.7 & 10.8 & 36.4 & 15.4 \\
SAM 3D Body~\cite{sam3dbody}, stock & 61.5 & 17.1 & 45.7 & 16.4 \\
Fine-tuned, no truncation (early) & 36.3 & 11.2 & 28.2 & 10.4 \\
+ synthetic truncation (early) & 31.8 & 10.7 & 28.6 & 10.3 \\
+ synthetic truncation (converged) & 29.0 & 9.74 & 27.2 & 9.64 \\
+ prior-stage continuation (ctrl) & 29.1 & 9.75 & 27.1 & 9.50 \\
+ real trunc., visible-part only & 29.8 & 9.87 & 27.9 & 9.69 \\
+ real trunc., full-joint only & \textbf{26.3} & \textbf{8.94} & \textbf{25.6} & \textbf{8.91} \\
+ real trunc.\ + \twinbox{} (\ours{}) & 26.4 & 9.05 & 26.1 & 9.17 \\
\midrule
\multicolumn{5}{@{}l}{\textbf{Odometry} with HaWoR hands and infiller, no smoothing} \\
DROID-SLAM~\cite{teed2021droid} + Metric3D~\cite{hu2024metric3dv2} & 35.1 & 11.7 & 40.0 & 17.0 \\
MegaSaM + MoGe-2 & 28.4 & 11.0 & 38.3 & 16.5 \\
Ground-truth camera & -- & -- & 38.3 & 16.1 \\
\midrule
\multicolumn{5}{@{}l}{\textbf{Odometry} with \ours{} hands, infilling and smoothing} \\
MegaSaM + MoGe-2 & 26.4 & 9.05 & 26.1 & 9.17 \\
DPVO~\cite{teed2023dpvo} + MoGe-2~\cite{wang2025moge2} & 25.0 & 8.81 & 26.6 & 9.51 \\
Ground-truth camera & 23.0 & 7.82 & 23.6 & 8.32 \\
\bottomrule
\end{tabular*}
\end{adjustbox}
\end{minipage}\hfill
\begin{minipage}[t]{0.47\textwidth}
\centering\small
\caption{\textbf{Temporal refinement on HOT3D.} (a) Right hand with foreground-masked odometry. (b) Both hands with unmasked odometry. $\Delta$ compares ungated \califlow{} plus smoothing with gated smoothing alone (W-MPJPE, mm, 95\% intervals over recordings).}
\label{tab:califlow_strata}
\PairedTable
\begin{adjustbox}{width=\linewidth}
\begin{tabular*}{1.28\linewidth}{@{\extracolsep{\fill}}l cc cc@{}}
\toprule
& \multicolumn{2}{c}{HOT3D Aria} & \multicolumn{2}{c}{HOT3D Quest3} \\
\cmidrule(lr){2-3}\cmidrule(lr){4-5}
(a) Refinement & W & WA & W & WA \\
\midrule
Infiller only & 28.1 & 9.31 & 28.2 & 9.61 \\
+ Hampel gate + Whittaker & 26.4 & 9.05 & 26.1 & 9.17 \\
+ ungated \califlow{} + Whittaker & 25.7 & 8.98 & 24.9 & 8.83 \\
+ gated \califlow{} + Whittaker & 25.8 & 8.98 & 25.0 & 8.84 \\
\bottomrule
\end{tabular*}
\end{adjustbox}
\par\smallskip
\begin{adjustbox}{width=\linewidth}
\begin{tabular*}{1.28\linewidth}{@{\extracolsep{\fill}}l r c c c@{}}
\toprule
(b) Stratum & Frames & Smoother & + \califlow{} & $\Delta$ [95\% CI] \\
\midrule
\multicolumn{5}{@{}l}{\textbf{Visible joints} out of 21} \\
2--5 & 1,855 & 33.00 & 29.58 & $-3.42$ [$-4.79$, $-2.46$] \\
6--10 & 1,932 & 30.69 & 28.68 & $-2.01$ [$-4.36$, $+0.33$] \\
11--15 & 2,029 & 28.53 & 25.65 & $-2.88$ [$-4.17$, $-1.81$] \\
16--20 & 9,717 & 27.26 & 26.27 & $-0.99$ [$-1.57$, $-0.41$] \\
21 (fully visible) & 85,137 & 24.99 & 24.44 & $-0.54$ [$-0.98$, $-0.09$] \\
\midrule
\multicolumn{5}{@{}l}{\textbf{Gap proximity} in frames to the nearest out-of-view frame} \\
1--5 & 2,315 & 28.36 & 25.87 & $-2.48$ [$-3.30$, $-1.70$] \\
6--15 & 4,516 & 34.47 & 32.04 & $-2.43$ [$-3.43$, $-1.48$] \\
${>}\,15$ or none & 93,839 & 25.04 & 24.45 & $-0.59$ [$-0.99$, $-0.19$] \\
\midrule
All frames & 100,670 & 25.54 & 24.82 & $-0.72$ [$-1.12$, $-0.31$] \\
\bottomrule
\end{tabular*}
\end{adjustbox}
\end{minipage}
\end{table}

\paragraph{Framing on truncated hands.}
On the three unseen datasets in \cref{tab:boxes}, switching from visible-part to full-joint boxes shifts mean wrist range bias by at most 4.0 percentage points for \twinbox{}, 9.6 for uniform jitter and 10.0 for random padding. Across nine box conventions, jitter gives the smallest spread on OakInk2 and \twinbox{} on HO-Cap. The two tie on SHOW3D at the reported precision. With SAM~3.1 boxes, full-joint training incurs at least 84\,mm wrist error on each dataset. \twinbox{} stays below 69\,mm with either SAM~3.1 or YOLO boxes.

\paragraph{Hand network and odometry.}
\Cref{tab:ablation} isolates the effects of the hand network and camera estimates on HOT3D. On HOT3D Aria, right-hand W-MPJPE is 26.3\,mm with full-joint training and 26.4\,mm with \twinbox{}. On HOT3D Quest3, switching from HaWoR's hand network to ours at fixed odometry and smoothing lowers W-MPJPE from 36.4 to 26.1\,mm.

Changing only HaWoR's odometry to MegaSaM and MoGe-2 lowers HOT3D Aria W-MPJPE from 35.1 to 28.4\,mm. With our hands, infilling and smoothing fixed, MegaSaM gives 26.4\,mm, DPVO~\cite{teed2023dpvo} with MoGe-2 gives 25.0\,mm and ground-truth cameras give 23.0\,mm.

\paragraph{Temporal refinement.}
\Cref{tab:califlow_strata} compares temporal refinement under two odometry settings. With foreground masking, gated \califlow{} lowers right-hand W-MPJPE on HOT3D Aria from 26.4 to 25.8\,mm. Ungated \califlow{} gives 25.7\,mm. We use gating in the full system.

With unmasked odometry, we score both hands. Across 100{,}670 hand-frames, ungated \califlow{} followed by smoothing lowers W-MPJPE by 0.72\,mm over gated smoothing alone. The gain is 3.42\,mm with 2 to 5 visible joints, 0.54\,mm with all joints visible and 2.48\,mm within five frames of a gap.

\paragraph{Gap filling and simulator controls.}
With smoothed endpoints fixed, \califlow{} lowers camera-frame MPJPE by 28.0\,mm over linear interpolation on curved interior gaps. The full pipeline also refines the endpoints (\cref{fig:qual_califlow_corner}).

We train each variant for 84k steps to isolate the effect of the simulator and loss. Averaged equally across HOT3D splits, right-hand W-MPJPE is 27.9\,mm with smoothing alone, 27.8\,mm with truncation-independent corruption ($a_k=0$ in \cref{eq:simulator}) and 26.7\,mm with calibrated corruption. Replacing flow matching with direct regression at $\tau=0$ raises the error by 0.5\,mm.

\section{Conclusions and Limitations}
\label{sec:conclusion}
At the image border, a smaller visible region can look like a change in hand distance. \twinbox{} reduces this ambiguity by pairing two crops with one complete 3D target. When the hand leaves the frame, \califlow{} uses the surrounding observations to recover its motion. \califlow{} improves most over smoothing when only two to five joints remain visible. The gains persist with shared boxes, tracks or camera estimates.

\paragraph{Limitations.}
World-space reconstruction still requires offline odometry, known intrinsics and perspective rectification. Our short windows leave long-term drift and loop closure untested. Hands entering the frame provide little motion history, and unfamiliar hand sizes introduce scale ambiguity without cues such as object contact. On factory footage without 3D ground truth, projected alignment and temporal stability alone cannot establish depth accuracy.

\FloatBarrier
\renewcommand{\bibfont}{\fontsize{9}{10.7}\selectfont}
\setlength{\bibsep}{1.60pt plus 0.2pt minus 0.3pt}
\bibliographystyle{plainnat}
\bibliography{reference}

\clearpage
\beginappendix
\suppressfloats[t]
\renewcommand{\thetable}{A\arabic{table}}
\renewcommand{\thefigure}{A\arabic{figure}}
\renewcommand{\theHtable}{A\arabic{table}}
\renewcommand{\theHfigure}{A\arabic{figure}}
\setcounter{table}{0}
\setcounter{figure}{0}

\section{Metric Scale, World-Space Generalization, and Camera Controls}
\label{sec:supp_unseen_world}

\paragraph{Metric scale.}
Both W-MPJPE and WA-MPJPE fit a $\mathrm{Sim}(3)$ transform, across the first two frames or across the 100-frame window, which can absorb global scale error. \Cref{tab:metric_world} re-scores the same HOT3D windows under rigid $\mathrm{SE}(3)$ alignment without scale fitting alongside per-window similarity scale deviation. Replacing two-frame $\mathrm{Sim}(3)$ with rigid $\mathrm{SE}(3)$ changes \ours{}'s W-MPJPE by only 0.1\,mm on HOT3D Aria at a 3.3\% mean window scale deviation, whereas HaWoR~\cite{zhang2025hawor} degrades by 3.0\,mm and its rigidly window-aligned error nearly doubles. The small difference for \ours{} suggests that scale fitting accounts for little of its accuracy on these windows.

\begin{table}[!htbp]
\centering\small
\caption{\textbf{Metric scale in world space.} Right-hand errors (mm, $\downarrow$) on the 100-frame windows of the HaWoR protocol on HOT3D ground-truth tracks. \emph{W} aligns the first two frames by a similarity (Sim(3), the protocol) or a rigid transform (SE(3)); \emph{WA} aligns the whole window. \emph{Scale}: scale of the per-window similarity fit, as mean $|\log s|$ in percent and as the share of frames in windows with $|s-1|>10\%$. \ours{} uses the unmasked MegaSaM + MoGe-2 camera and the ungated \califlow{} of \cref{tab:califlow_strata}b, rather than the camera of \cref{tab:world}; HaWoR runs its own pipeline and reproduces \cref{tab:world} to within 0.4\,mm.}
\label{tab:metric_world}
\setlength{\tabcolsep}{3.2pt}
\adjustbox{max width=\linewidth}{\begin{tabular}{l cccccc cccccc}
\toprule
& \multicolumn{6}{c}{HOT3D Aria (348 clips, 49,267 frames)} & \multicolumn{6}{c}{HOT3D Quest3 (26 clips, 3,741 frames)} \\
\cmidrule(lr){2-7}\cmidrule(lr){8-13}
& \multicolumn{2}{c}{W} & \multicolumn{2}{c}{WA} & \multicolumn{2}{c}{Scale} & \multicolumn{2}{c}{W} & \multicolumn{2}{c}{WA} & \multicolumn{2}{c}{Scale} \\
\cmidrule(lr){2-3}\cmidrule(lr){4-5}\cmidrule(lr){6-7}\cmidrule(lr){8-9}\cmidrule(lr){10-11}\cmidrule(lr){12-13}
Method & Sim(3) & SE(3) & Sim(3) & SE(3) & $|\log s|$ & ${>}\,10\%$ & Sim(3) & SE(3) & Sim(3) & SE(3) & $|\log s|$ & ${>}\,10\%$ \\
\midrule
HaWoR (own camera) & 35.0 & 38.0 & 11.6 & 20.6 & 5.1 & 6.5 & 40.4 & 38.3 & 17.0 & 19.0 & 8.9 & 26.5 \\
\ours{} & 27.4 & 27.5 & 9.62 & 11.1 & 3.3 & 3.3 & 26.2 & 25.6 & 9.13 & 10.0 & 3.2 & 7.1 \\
\ours{}, ground-truth camera & 22.3 & 21.7 & 7.76 & 8.23 & 1.9 & 0.9 & 23.0 & 21.3 & 8.04 & 8.32 & 2.2 & 4.4 \\
\bottomrule
\end{tabular}}
\end{table}

\begin{table}[!htbp]
\centering\small
\caption{\textbf{World-space reconstruction beyond HOT3D.} Right-hand W-, WA- and PA-MPJPE (mm) under the HaWoR protocol of \cref{tab:world} (ground-truth tracks, 100-frame windows); brackets give 95\% clip-bootstrap intervals (10,000 resamples), and paired differences resample both methods together. H2O (46 test clips) and OakInk2 (197 egocentric 5\,s test windows; the windows without a right-hand segment of at least 16 frames are not scored) are unseen by all methods, including our hand network and \califlow{}. Our system uses an unmasked MegaSaM~\cite{li2025megasam} configuration with MoGe-2~\cite{wang2025moge2} depth priors and metric scale; on HOT3D Aria it gives 27.4\,mm W (HaWoR 35.2\,mm in the same run), whereas the camera of \cref{tab:world} gives 25.8\,mm.}
\label{tab:unseen_world}
\setlength{\tabcolsep}{3pt}
\adjustbox{max width=\linewidth}{\begin{tabular}{llccc}
\toprule
Dataset (clips) & Method & W & WA & PA \\
\midrule
\multirow{3}{*}{H2O (46)} & \ours{} & \textbf{15.67} [14.64, 16.80] & \textbf{8.70} [8.46, 8.94] & \textbf{5.75} [5.60, 5.92] \\
 & HaWoR~\cite{zhang2025hawor} & 37.39 [30.65, 45.51] & 18.44 [16.51, 20.64] & 6.59 [6.38, 6.82] \\
 & MINT~\cite{mint} & 52.25 [48.33, 56.18] & 24.11 [22.94, 25.29] & 7.14 [6.94, 7.35] \\
\midrule
\multirow{3}{*}{OakInk2 (179 of 197)} & \ours{} & \textbf{24.98} [22.62, 27.51] & \textbf{11.67} [11.17, 12.20] & \textbf{8.01} [7.78, 8.27] \\
 & HaWoR~\cite{zhang2025hawor} & 42.86 [38.53, 47.59] & 20.16 [19.08, 21.32] & 9.30 [8.95, 9.66] \\
 & MINT~\cite{mint} & 56.60 [49.84, 64.17] & 22.65 [21.34, 23.99] & 9.55 [9.17, 9.95] \\
\midrule
\multicolumn{5}{l}{\emph{Paired differences}} \\
\midrule
H2O & \ours{} $-$ HaWoR & $-21.72$ [$-29.85$, $-15.11$] & $-9.74$ [$-11.92$, $-7.92$] & $-0.84$ [$-0.99$, $-0.71$] \\
H2O & \ours{} $-$ MINT & $-36.58$ [$-40.37$, $-32.97$] & $-15.41$ [$-16.63$, $-14.22$] & $-1.39$ [$-1.57$, $-1.22$] \\
OakInk2 & \ours{} $-$ HaWoR & $-17.88$ [$-21.89$, $-14.25$] & $-8.49$ [$-9.56$, $-7.48$] & $-1.29$ [$-1.55$, $-1.04$] \\
OakInk2 & \ours{} $-$ MINT & $-31.62$ [$-38.08$, $-25.89$] & $-10.97$ [$-12.14$, $-9.83$] & $-1.53$ [$-1.85$, $-1.23$] \\
\bottomrule
\end{tabular}}
\end{table}

\paragraph{Zero-shot world-space intervals and camera controls.}
\Cref{tab:unseen_world} evaluates unseen H2O~\cite{kwon2021h2o} and OakInk2~\cite{zhan2024oakink2} egocentric test clips zero-shot with 95\% clip-bootstrap intervals; every paired W-, WA-, and PA-MPJPE interval against HaWoR and MINT~\cite{mint} excludes zero, and bilateral scoring preserves the same margins (\ours{} outperforms HaWoR on 97.5\% of tracked bimanual windows on H2O and 95.1\% on OakInk2). \Cref{tab:unseen_diag} isolates the contribution of visual odometry. Supplying HaWoR with our MegaSaM~\cite{li2025megasam} + MoGe-2~\cite{wang2025moge2} camera and temporal chain leaves substantial gaps on both datasets, and under oracle ground-truth cameras our hand network and temporal chain still outperform HaWoR's hand network and infiller by 13.7\,mm on H2O and 12.8\,mm on OakInk2.

\begin{table}[!htbp]
\centering\small
\caption{\textbf{Diagnostics of world-space results beyond HOT3D.} Right-hand W-MPJPE (mm, $\downarrow$) on the clips of \cref{tab:unseen_world}; brackets give 95\% clip-bootstrap intervals. GT: ground truth; \emph{HaWoR + our VO \& chain} swaps only the hand network; the last row compares our hands and temporal chain with HaWoR's hands and infiller when both receive ground-truth cameras. Because H2O and OakInk2 exhibit slow head motion (median speed 0.025 and 0.022\,m/s vs.\ 0.106\,m/s on HOT3D Aria), ground-truth cameras alter our error by at most 2.1\,mm and these datasets primarily test metric hand localization.}
\label{tab:unseen_diag}
\setlength{\tabcolsep}{10pt}
\begin{tabular}{lcc}
\toprule
Configuration & H2O & OakInk2 \\
\midrule
\ours{} & 15.67 & 24.98 \\
\ours{}, GT camera & 15.73 & 22.87 \\
HaWoR + our VO \& chain & 28.92 & 34.54 \\
HaWoR, GT camera & 29.41 & 35.65 \\
\midrule
$\Delta$, GT cam.\ (ours $-$ HaWoR) & $-13.68$ {\scriptsize[$-15.64$, $-11.68$]} & $-12.79$ {\scriptsize[$-14.97$, $-10.63$]} \\
\bottomrule
\end{tabular}
\end{table}

\paragraph{Camera configurations and two-axis benchmark design.}
We mask the foreground for MegaSaM in the main HOT3D world-space comparison, the hand-network and odometry ablations, and the right-hand refinement study. We use unmasked MegaSaM with MoGe-2 depth priors and metric scale for H2O and OakInk2, bilateral refinement, and the scale, shared-detector and simulator controls. HOT3D~\cite{banerjee2025hot3d} tests rapid head motion and border crossings on shared subjects. H2O and OakInk2 test unseen hardware, scenes and subjects under slower head motion.

\section{Shared-Detector Evaluation}
\label{sec:supp_detector}

We use ground-truth boxes for crop-based regressors and ground-truth tracks for the main world-space comparison. To test sensitivity to detection, we give both systems the same tracks and score frames covered by both systems and all three track sources. \Cref{tab:det_world} shows how the W-MPJPE gap between \ours{} and HaWoR changes with the track source. On HOT3D Aria, our lead grows from 7.9\,mm with ground-truth tracks to 22.4\,mm with HaWoR detections and 38.3\,mm with our linked detections before SAM~3.1~\cite{sam3} completion. Both detector sources widen the gap on both HOT3D splits. In the camera-frame comparison in \cref{tab:det_camera}, \ours{} achieves 8.86\,mm RTE on matched HOT3D Aria hands and 7.52\,mm on HOT3D Quest3. Every crop baseline has more than three times this error with either rectified or native crops. On matched interior hands, replacing ground-truth boxes with detector boxes changes RTE by at most 3.3\,mm for any method.

\begin{table}[!htbp]
\centering\small
\caption{\textbf{World-space results when both systems use the same tracks.} Right-hand W / WA-MPJPE (mm) under the HaWoR protocol on common frames covered by all three track sources and both systems on HOT3D Aria and Quest3; parentheses give per-clip median W, and $\Delta$W is ours minus HaWoR with a 95\% clip-bootstrap interval. Track sources are the ground-truth tracks of \cref{tab:world}, our linked detection tracks before SAM~3.1 completion, and HaWoR's native detection and tracking. Each system then runs its own pipeline: HaWoR with DROID-SLAM~\cite{teed2021droid}, Metric3D~\cite{hu2024metric3dv2}, and its infiller; ours with our hand network, the unmasked MegaSaM configuration of \cref{tab:unseen_world}, gated \califlow{}, and smoothing.}
\label{tab:det_world}
\setlength{\tabcolsep}{3pt}
\resizebox{\linewidth}{!}{%
\begin{tabular}{l ccc ccc}
\toprule
& \multicolumn{3}{c}{HOT3D Aria} & \multicolumn{3}{c}{HOT3D Quest3} \\
\cmidrule(lr){2-4}\cmidrule(lr){5-7}
Track source & \ours{} & HaWoR & $\Delta$W & \ours{} & HaWoR & $\Delta$W \\
\midrule
Ground-truth tracks & 20.29 / 8.32 (15.9) & 28.16 / 10.56 (21.1) & $-7.86$ [$-14.78$, $-3.47$] & 19.58 / 7.87 (14.3) & 31.18 / 15.38 (24.3) & $-11.60$ [$-19.41$, $-2.09$] \\
Our detections & 21.16 / 8.56 (16.9) & 59.47 / 15.01 (31.4) & $-38.31$ [$-84.07$, $-13.80$] & 20.24 / 8.01 (14.2) & 37.74 / 19.13 (31.5) & $-17.51$ [$-25.97$, $-7.96$] \\
HaWoR's detections & 24.55 / 9.09 (17.1) & 46.91 / 15.62 (33.7) & $-22.36$ [$-31.17$, $-16.38$] & 23.99 / 9.13 (14.5) & 45.58 / 19.10 (32.2) & $-21.59$ [$-34.72$, $-9.16$] \\
\bottomrule
\end{tabular}}
\end{table}

\begin{table}[!htbp]
\centering\small
\caption{\textbf{Camera-frame results with a shared detector.} Every per-frame regressor receives either ground-truth boxes or the boxes of our linked detection tracks before SAM~3.1 completion. Detector boxes are scored on matched detections, and the last column compares the two box sources on the same matched hands (RTE, with 95\% clip-bootstrap interval of the change). On HOT3D, WiLoR and \ours{} share training subjects with the evaluation split while HaMeR, SAM~3D Body, and EgoHand are zero-shot (unseen-domain detector-box results are in \cref{tab:boxes_w2_unseen}; in-domain temporal HaWoR is compared in \cref{tab:det_world}). MPJPE is wrist-relative; errors in mm.}
\label{tab:det_camera}
\renewcommand{\arraystretch}{0.94}
\setlength{\tabcolsep}{3.4pt}
\adjustbox{max width=\linewidth}{\begin{tabular}{l cccc cccc c}
\toprule
& \multicolumn{4}{c}{Ground-truth boxes} & \multicolumn{4}{c}{Detector boxes (matched)} & Same hands \\
\cmidrule(lr){2-5}\cmidrule(lr){6-9}\cmidrule(lr){10-10}
Method & MPJPE & PA & RTE & MRRPE & MPJPE & PA & RTE & MRRPE & RTE: GT $\rightarrow$ detector ($\Delta$) \\
\midrule
\multicolumn{10}{l}{\emph{HOT3D Aria}} \\
\midrule
HaMeR~\cite{pavlakos2024hamer} (native) & 57.87 & 9.21 & 56.21 & 68.58 & 57.08 & 9.18 & 43.98 & 54.60 & 44.80 $\rightarrow$ 43.97 ($-0.83$ [$-1.14$, $-0.52$]) \\
HaMeR~\cite{pavlakos2024hamer} (rect.) & 21.83 & 9.31 & 64.24 & 72.30 & 19.94 & 9.27 & 49.05 & 57.90 & 50.55 $\rightarrow$ 49.04 ($-1.51$ [$-2.03$, $-0.98$]) \\
WiLoR~\cite{potamias2025wilor} (native) & 13.08 & 6.36 & 53.59 & 54.77 & 12.89 & 6.36 & 49.70 & 51.17 & 52.28 $\rightarrow$ 49.70 ($-2.57$ [$-2.88$, $-2.29$]) \\
WiLoR~\cite{potamias2025wilor} (rect.) & 36.15 & 6.38 & 50.28 & 48.95 & 39.29 & 6.38 & 45.60 & 45.35 & 48.91 $\rightarrow$ 45.60 ($-3.32$ [$-3.78$, $-2.87$]) \\
SAM 3D Body~\cite{sam3dbody} & 21.82 & 8.24 & 43.62 & 50.35 & 19.60 & 8.13 & 36.37 & 36.94 & 38.11 $\rightarrow$ 36.36 ($-1.75$ [$-2.23$, $-1.35$]) \\
EgoHand~\cite{egohand} & 18.48 & 8.24 & 36.74 & 41.12 & 17.56 & 8.09 & 31.30 & 37.14 & 34.59 $\rightarrow$ 31.29 ($-3.29$ [$-4.30$, $-2.33$]) \\
\midrule
\ours{} & \textbf{7.47} & \textbf{4.46} & \textbf{9.09} & \textbf{12.68} & \textbf{6.88} & \textbf{4.36} & \textbf{8.86} & \textbf{12.23} & 8.27 $\rightarrow$ 8.86 ($+0.59$ [$+0.37$, $+0.81$]) \\
\midrule
\multicolumn{10}{l}{\emph{HOT3D Quest3}} \\
\midrule
HaMeR~\cite{pavlakos2024hamer} (native) & 48.04 & 9.11 & 44.41 & 66.48 & 41.25 & 8.84 & 34.28 & 44.94 & 33.38 $\rightarrow$ 34.28 ($+0.89$ [$-0.60$, $+2.50$]) \\
HaMeR~\cite{pavlakos2024hamer} (rect.) & 20.67 & 8.60 & 50.67 & 73.14 & 16.52 & 8.57 & 34.38 & 43.21 & 36.25 $\rightarrow$ 34.38 ($-1.87$ [$-4.25$, $+0.33$]) \\
WiLoR~\cite{potamias2025wilor} (native) & 43.79 & 8.19 & 43.73 & 62.75 & 38.72 & 8.02 & 32.00 & 42.06 & 33.05 $\rightarrow$ 32.00 ($-1.06$ [$-2.02$, $-0.19$]) \\
WiLoR~\cite{potamias2025wilor} (rect.) & 18.03 & 7.86 & 57.12 & 75.50 & 15.16 & 7.78 & 39.51 & 46.40 & 42.10 $\rightarrow$ 39.51 ($-2.59$ [$-4.12$, $-1.27$]) \\
SAM 3D Body~\cite{sam3dbody} & 20.50 & 8.64 & 41.74 & 48.65 & 17.27 & 8.24 & 33.81 & 33.24 & 35.53 $\rightarrow$ 33.81 ($-1.72$ [$-3.13$, $-0.38$]) \\
EgoHand~\cite{egohand} & 16.91 & 7.93 & 32.38 & 40.49 & 15.53 & 7.68 & 24.55 & 31.73 & 27.56 $\rightarrow$ 24.55 ($-3.01$ [$-5.39$, $-0.75$]) \\
\midrule
\ours{} & \textbf{7.83} & \textbf{4.78} & \textbf{9.82} & \textbf{14.77} & \textbf{6.89} & \textbf{4.57} & \textbf{7.52} & \textbf{10.39} & 7.77 $\rightarrow$ 7.52 ($-0.25$ [$-1.10$, $+0.54$]) \\
\bottomrule
\end{tabular}}
\end{table}

\section{Truncation Analysis and Bounding-Box Controls}
\label{sec:supp_fixed}
\label{sec:supp_boxes}

\paragraph{Final system reconstruction across truncation strata.}
\Cref{tab:trunc_world} stratifies full-system outputs by visible joint count on unseen OakInk2 and H2O while holding ground-truth tracks, cameras, and temporal chain fixed so only the hand network varies. \ours{} improves upon HaWoR's hand network in every stratum and metric, with paired intervals on truncated hands excluding zero across W-MPJPE, PA-MPJPE, and camera-frame wrist error; on OakInk2, the wrist-error lead reaches 19.6\,mm across truncated hands and 27.4\,mm when 5 or fewer joints remain in view.

\begin{table}[!htbp]
\centering\small
\caption{\textbf{Final reconstruction versus truncation with the upstream held fixed.} Right-hand errors (mm, $\downarrow$) of the whole system's output on the ground-truth tracks of the H2O and OakInk2 clips of \cref{tab:unseen_world}, the two datasets unseen by every module, by the number of the 21 ground-truth joints inside the image. \ours{} and \emph{HaWoR hand} share the tracks, the MegaSaM + MoGe-2 camera, and the full temporal chain (infiller, gated \califlow{}, Whittaker smoothing), so that only the hand network differs; HaWoR's official pipeline (its own SLAM and infiller) is listed for reference. W: W-MPJPE (Sim(3) on the first two frames of each 100-frame window); PA: PA-MPJPE; Cam.\ wrist: wrist error in the camera frame without alignment, each output brought into its own estimated camera. $\Delta$: \ours{} minus HaWoR hand on the same frames, 95\% interval over clips (10{,}000 resamples; every OakInk2 clip is a different recording). The W-MPJPE of the \emph{All} rows reproduces \cref{tab:unseen_world,tab:unseen_diag}.}
\label{tab:trunc_world}
\renewcommand{\arraystretch}{0.92}
\setlength{\tabcolsep}{3.2pt}
\resizebox{\textwidth}{!}{%
\begin{tabular}{lr ccc c ccc cc}
\toprule
& & \multicolumn{3}{c}{W} & PA & \multicolumn{3}{c}{Cam.\ wrist} & \multicolumn{2}{c}{HaWoR official} \\
\cmidrule(lr){3-5}\cmidrule(lr){6-6}\cmidrule(lr){7-9}\cmidrule(lr){10-11}
Stratum & Frames & \ours{} & HaWoR hand & $\Delta$ [95\% CI] & $\Delta$ [95\% CI] & \ours{} & HaWoR hand & $\Delta$ [95\% CI] & W & Cam.\ wrist \\
\midrule
\multicolumn{11}{l}{\emph{OakInk2, unseen (179 clips; joints in view)}} \\
2--5 & 1,856 & 34.1 & 44.2 & $-10.1$ [$-21.2$, $+0.1$] & $-3.7$ [$-4.8$, $-2.6$] & 51.6 & 79.0 & $-27.4$ [$-45.9$, $-10.8$] & 52.1 & 90.0 \\
6--10 & 2,051 & 34.1 & 39.4 & $-5.3$ [$-11.9$, $+1.5$] & $-1.9$ [$-2.4$, $-1.4$] & 52.1 & 59.2 & $-7.1$ [$-16.6$, $+3.1$] & 49.6 & 63.6 \\
11--15 & 1,846 & 32.2 & 34.9 & $-2.7$ [$-6.4$, $+1.0$] & $-1.7$ [$-2.5$, $-0.8$] & 41.0 & 54.4 & $-13.4$ [$-21.1$, $-5.9$] & 44.8 & 58.9 \\
16--20 & 4,152 & 22.4 & 31.7 & $-9.3$ [$-12.7$, $-5.8$] & $-1.3$ [$-2.2$, $-0.6$] & 34.6 & 59.7 & $-25.0$ [$-31.1$, $-19.0$] & 35.5 & 61.5 \\
21 (fully visible) & 14,814 & 22.4 & 33.4 & $-11.0$ [$-13.1$, $-9.0$] & $-0.8$ [$-1.0$, $-0.6$] & 34.4 & 42.4 & $-8.0$ [$-10.9$, $-5.2$] & 42.6 & 42.5 \\
2--20 (truncated) & 9,905 & 28.9 & 36.2 & $-7.4$ [$-10.8$, $-4.2$] & $-1.9$ [$-2.5$, $-1.5$] & 42.6 & 62.2 & $-19.6$ [$-25.5$, $-13.7$] & 43.3 & 66.8 \\
1--5 frames from out of view & 355 & 31.3 & 37.5 & $-6.3$ [$-11.5$, $-1.8$] & $-1.5$ [$-2.2$, $-0.9$] & 49.2 & 77.7 & $-28.6$ [$-39.6$, $-17.3$] & 60.3 & 93.9 \\
6--15 frames from out of view & 692 & 42.8 & 48.1 & $-5.2$ [$-11.3$, $+0.9$] & $-1.7$ [$-2.2$, $-1.1$] & 46.4 & 64.2 & $-17.8$ [$-26.9$, $-8.7$] & 67.0 & 74.1 \\
All scored frames & 24,719 & 25.0 & 34.5 & $-9.6$ [$-11.6$, $-7.7$] & $-1.3$ [$-1.5$, $-1.0$] & 37.7 & 50.4 & $-12.6$ [$-15.8$, $-9.5$] & 42.9 & 52.2 \\
\midrule
\multicolumn{11}{l}{\emph{H2O, unseen (46 clips)}} \\
2--20 (truncated) & 563 & 22.6 & 43.6 & $-21.0$ [$-39.1$, $-10.8$] & $-1.0$ [$-1.6$, $-0.2$] & 14.8 & 23.9 & $-9.2$ [$-12.5$, $-5.6$] & 42.0 & 31.6 \\
21 (fully visible) & 29,885 & 15.5 & 28.6 & $-13.1$ [$-15.2$, $-11.1$] & $-0.8$ [$-1.0$, $-0.7$] & 10.4 & 35.1 & $-24.6$ [$-26.3$, $-22.9$] & 37.3 & 36.2 \\
All scored frames & 30,448 & 15.7 & 28.9 & $-13.2$ [$-15.3$, $-11.2$] & $-0.8$ [$-1.0$, $-0.7$] & 10.5 & 34.9 & $-24.4$ [$-26.1$, $-22.7$] & 37.4 & 36.1 \\
\bottomrule
\end{tabular}}
\vspace{-4pt}
\end{table}

\paragraph{Training-box and real-box matrices.}
\Cref{tab:boxes_controlled} compares crop augmentation and paired supervision from a shared Stage-2 checkpoint. The continuous \twinbox{} mixture gives the smallest spread across nine box conventions in this control. \Cref{tab:boxes_w2_unseen} evaluates the final models on crops warped from full frames. Averaging the visible-box errors on OakInk2, HO-Cap~\cite{wang2025hocap} and SHOW3D~\cite{rim2026show3d} equally gives 57.3\,mm for visible-part training, 88.0\,mm for full-joint training and 58.5\,mm for \twinbox{}. On HOT3D, \twinbox{} stays within 0.5\,mm of full-joint training on both splits. With either SAM~3.1 or YOLO boxes, \twinbox{} gives lower wrist error than visible-part training on OakInk2 and HO-Cap. Visible-part training gives lower error on SHOW3D.

\begin{table}[!htbp]
\centering\small
\caption{\textbf{Controlled training-box ablations on unseen truncated hands.} Final-stage variants trained from a shared intermediate checkpoint under identical optimization settings and real-truncated supervision from HOT3D and Gen-HumanEgo. Each unseen test set is scored under both the visible-part box and the full-joint box, reporting camera-frame wrist error (mm, $\downarrow$) / median range bias (\%), mean per-hand range-bias shift between the two boxes (\emph{Box sens.}, pt), and per-hand range-bias spread across nine geometric box conventions (\emph{9-conv}, pt).}
\label{tab:boxes_controlled}
\setlength{\tabcolsep}{2.8pt}
\resizebox{\linewidth}{!}{%
\begin{tabular}{l cc cc cc ccc ccc}
\toprule
& \multicolumn{2}{c}{OakInk2} & \multicolumn{2}{c}{HO-Cap} & \multicolumn{2}{c}{SHOW3D} & \multicolumn{3}{c}{Box sens.\ (pt)} & \multicolumn{3}{c}{9-conv spread (pt)} \\
\cmidrule(lr){2-3}\cmidrule(lr){4-5}\cmidrule(lr){6-7}\cmidrule(lr){8-10}\cmidrule(lr){11-13}
Training convention & Visible & Full-joint & Visible & Full-joint & Visible & Full-joint & Oak. & HO. & SHOW. & Oak. & HO. & SHOW. \\
\midrule
Visible-part only                 & 63.0 / $+10.0$ & 52.1 / $+6.2$  & 54.1 / $-1.8$ & 57.6 / $-5.7$ & 54.4 / $+6.2$  & 53.1 / $-2.6$ & $-5.2$ & $-5.0$ & $-10.8$ & 9.4 & 7.5 & 16.2 \\
Vis.\ + wide uniform jitter       & 64.0 / $+10.6$ & 56.7 / $+8.2$ & 51.3 / $-0.3$ & 53.5 / $-4.5$ & 54.5 / $+6.2$ & 51.1 / $-1.7$ & $-3.5$ & $-4.8$ & $-9.6$ & 8.4 & 7.3 & 15.5 \\
Vis.\ + 4-side random pad         & 62.4 / $+10.1$ & 53.6 / $+7.1$ & 51.7 / $-0.7$ & 53.1 / $-4.8$ & 55.5 / $+6.9$ & 51.6 / $-1.6$ & $-4.2$ & $-5.2$ & $-10.0$ & 8.5 & 7.2 & 15.9 \\
\twinbox{} (discrete pair)        & 64.6 / $+10.9$ & 71.4 / $+13.1$ & 51.1 / $-0.4$ & 54.1 / $-0.4$ & 57.8 / $+7.4$  & 49.9 / $+5.4$  & $+2.0$ & $+0.2$ & $-3.6$ & 9.3 & 6.6 & 15.1 \\
Continuous \twinbox{} mix         & 65.4 / $+10.9$ & 71.6 / $+13.2$ & 51.0 / $-0.7$ & 53.2 / $+0.0$ & 58.9 / $+8.0$ & 50.1 / $+5.3$ & $+1.9$ & $+0.6$ & $-4.2$ & \textbf{7.9} & \textbf{5.6} & \textbf{13.4} \\
\bottomrule
\end{tabular}}
\end{table}

\begin{table}[!htbp]
\centering\small
\caption{\textbf{Generalization to unseen full-frame segmentation and detector boxes.} Full-frame re-warped crops on truncated hands of three unseen datasets under tight visible-mesh pixel boxes (\emph{Vis.}), unseen SAM~3.1~\cite{sam3} tight mask boxes (\emph{SAM3}), expanded SAM~3.1 boxes (\emph{+15\%}), and raw WiLoR/HaWoR YOLO detector boxes (\emph{YOLO}), reporting camera-frame wrist error (mm) / median range bias (\%), alongside per-hand range-bias spread across nine geometric box conventions (pt). Bold marks the lowest wrist error or spread in each column. Controlled final-stage variants start from the same intermediate model under identical optimization settings: \emph{Prior-stage continuation} continues without expanded truncated supervision, \emph{Visible-part only} and \emph{Full-joint only} train under a single box convention, and \emph{No real trunc.}\ continues without real truncated crops.}
\label{tab:boxes_w2_unseen}
\setlength{\tabcolsep}{2.2pt}
\resizebox{\linewidth}{!}{%
\begin{tabular}{l ccccc ccccc ccccc}
\toprule
& \multicolumn{5}{c}{OakInk2} & \multicolumn{5}{c}{HO-Cap} & \multicolumn{5}{c}{SHOW3D} \\
\cmidrule(lr){2-6}\cmidrule(lr){7-11}\cmidrule(lr){12-16}
& \multicolumn{4}{c}{Wrist (mm) / bias (\%)} & 9-conv & \multicolumn{4}{c}{Wrist (mm) / bias (\%)} & 9-conv & \multicolumn{4}{c}{Wrist (mm) / bias (\%)} & 9-conv \\
Model & Vis. & SAM3 & $+15\%$ & YOLO & spread & Vis. & SAM3 & $+15\%$ & YOLO & spread & Vis. & SAM3 & $+15\%$ & YOLO & spread \\
\midrule
WiLoR~\cite{potamias2025wilor} & 321/$+40.0$ & 430/$+42.9$ & 384/$+40.5$ & 306/$+39.5$ & 56.7 & 235/$+30.0$ & 243/$+29.8$ & 232/$+27.4$ & 211/$+26.4$ & 38.8 & 241/$+22.7$ & 264/$+23.2$ & 238/$+18.5$ & 221/$+10.4$ & 73.3 \\
HaMeR~\cite{pavlakos2024hamer} & 549/$+60.9$ & 601/$+62.1$ & 559/$+62.6$ & 526/$+61.6$ & 81.9 & 432/$+48.2$ & 446/$+50.0$ & 437/$+50.1$ & 436/$+49.4$ & 55.4 & 281/$+30.2$ & 301/$+31.2$ & 280/$+29.0$ & 269/$+22.1$ & 77.2 \\
SAM 3D Body~\cite{sam3dbody} & 204/$+30.7$ & 232/$+32.4$ & 216/$+31.5$ & 203/$+31.4$ & 43.3 & 176/$+15.5$ & 173/$+14.5$ & 163/$+13.4$ & 166/$+13.6$ & 26.7 & 273/$+23.5$ & 285/$+24.2$ & 261/$+22.7$ & 253/$+18.6$ & 71.3 \\
EgoHand~\cite{egohand} & 315/$+55.2$ & 364/$+59.5$ & 330/$+54.3$ & 304/$+51.5$ & 49.3 & 379/$+57.1$ & 388/$+58.2$ & 361/$+55.9$ & 353/$+53.2$ & 46.1 & 252/$+34.9$ & 267/$+37.2$ & 232/$+31.2$ & 215/$+18.2$ & 68.8 \\
\midrule
No real trunc.\ & 78.7/$+14.7$ & 79.9/$+14.2$ & 80.2/$+14.4$ & 81.2/$+15.4$ & 10.5 & 62.0/$+4.6$ & 63.1/$+4.1$ & 63.8/$+4.0$ & 61.9/$+4.2$ & 9.59 & 73.0/$+11.7$ & 77.2/$+12.1$ & 73.2/$+11.0$ & 72.3/$+8.8$ & 18.9 \\
Prior-stage continuation & 69.7/$+12.6$ & 71.0/$+12.2$ & 71.3/$+12.2$ & 71.9/$+13.2$ & 9.97 & 66.4/$+2.5$ & 65.4/$+2.1$ & 66.4/$+2.4$ & 62.9/$+2.3$ & 10.1 & 67.0/$+9.9$ & 71.0/$+9.8$ & 67.5/$+8.8$ & 68.4/$+5.7$ & 18.9 \\
Visible-part only & 66.5/$+11.2$ & 68.6/$+11.2$ & 68.9/$+11.0$ & 68.5/$+11.8$ & 9.49 & 51.8/$-0.2$ & 53.6/$-0.4$ & \textbf{54.0/$\mathbf{-0.7}$} & 53.9/$-0.9$ & 7.76 & \textbf{53.7/$\mathbf{+6.3}$} & \textbf{57.9/$\mathbf{+6.4}$} & \textbf{55.5/$\mathbf{+5.2}$} & \textbf{58.3/$\mathbf{+2.1}$} & 16.6 \\
Full-joint only & 97.9/$+18.0$ & 98.3/$+17.7$ & 99.3/$+18.1$ & 98.9/$+18.4$ & 10.9 & 83.7/$+9.6$ & 84.0/$+9.3$ & 83.1/$+9.4$ & 81.2/$+8.7$ & 10.7 & 82.4/$+13.3$ & 85.9/$+13.8$ & 80.1/$+12.4$ & 78.3/$+9.8$ & 20.6 \\
\ours{} (\twinbox{}) & \textbf{65.7/$\mathbf{+11.5}$} & \textbf{66.8/$\mathbf{+11.2}$} & \textbf{67.0/$\mathbf{+11.1}$} & \textbf{68.1/$\mathbf{+12.3}$} & \textbf{9.18} & \textbf{51.7/$\mathbf{-0.8}$} & \textbf{53.4/$\mathbf{-1.3}$} & 54.1/$-1.3$ & \textbf{53.5/$\mathbf{-1.2}$} & \textbf{7.07} & 58.0/$+7.8$ & 61.4/$+7.7$ & 59.4/$+7.0$ & 60.1/$+5.9$ & \textbf{15.5} \\
\bottomrule
\end{tabular}}
\end{table}

\FloatBarrier
\section{\califlow{} Controls, Simulator, and Additional Benchmarks}
\label{sec:supp_califlow}
\label{sec:supp_more}
\label{sec:supp_e2e}

\paragraph{Observation-model, objective, and inference controls.}
\Cref{tab:califlow} compares training and inference choices. Each 84k-step run starts from scratch and modifies one simulator or objective factor under identical motion sources, architecture, and optimization. Truncation-calibrated flow matching lowers equal-split HOT3D W-MPJPE by 1.2\,mm over smoothing alone, whereas truncation-independent corruption ($a_k=0$) yields almost no gain and removing $\mathrm{AR}(1)$ temporal correlation forfeits a large share of the improvement. Fixing $\tau=0$ during training loses 0.5\,mm (degrading three-seed single-pass HOT3D Aria W-MPJPE from 27.62 to 28.29\,mm, $+0.67$\,mm [$+0.28, +1.06$]), as predicting the clean residual $r$ across $\tau \in [0, 1]$ regularizes $f_\phi$ against overfitting to correlated context $c$. At $\tau=0$, the squared residual loss targets the conditional mean $\mathbb{E}[r \mid c]$. We average predictions over independent Gaussian draws $\epsilon$ without ODE integration. At inference, a single 8-step ODE sample degrades HOT3D Aria W-MPJPE by $+0.79$\,mm, whereas 16-sample ODE averaging matches $\tau = 0$ accuracy at $8\times$ the sequential step cost.

\begin{figure}[!htbp]
\centering
\includegraphics[width=\linewidth]{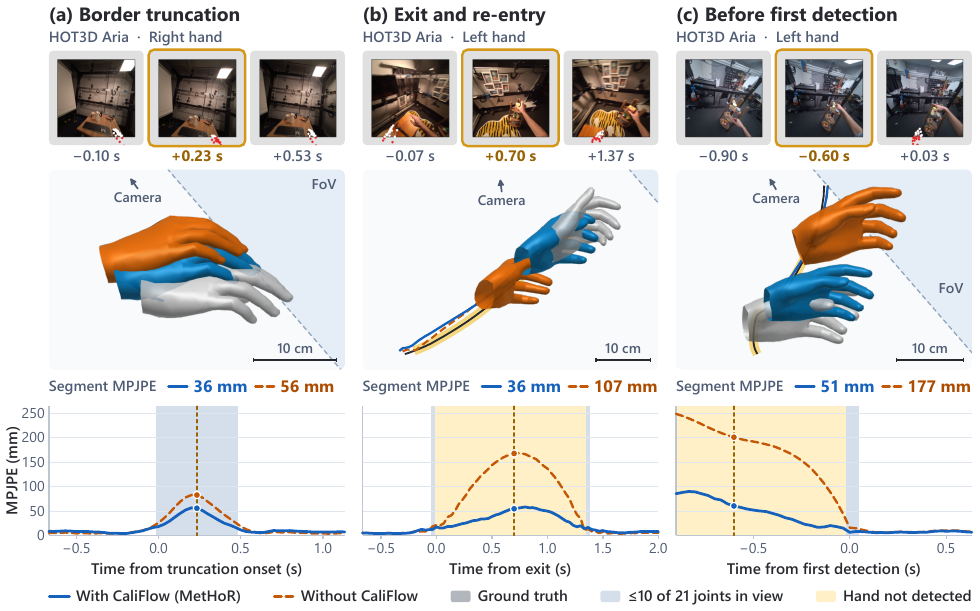}
\caption{\textbf{Hand motion near the image border.} The three selected HOT3D Aria sequences show partial visibility, re-entry and a gap before the first detection. Gold borders mark the frames rendered in 3D. Both methods use the same observations and estimated cameras. Orange shows gated smoothing and linear gap filling. The full pipeline (blue) also refines the observed endpoints before filling gaps. Grey denotes ground truth. Curves show unaligned per-frame joint error. The numbers average the highlighted segment in each example.}
\label{fig:qual_califlow_corner}
\end{figure}

\begin{table}[!htbp]
\begin{minipage}[t]{0.485\textwidth}
\centering\small
\caption{\textbf{Training and sampling for \califlow{}.} \textbf{(a)}~Right-hand W-MPJPE (mm, $\downarrow$) averaged equally over HOT3D splits. Controls share hand estimates, smoothing and the lightweight camera setup. \textbf{(b)}~With weights fixed, we compare one ODE draw and the mean of 16 draws against the mean at $\tau=0$. We use single-pass refinement ($\alpha=0.5$) on 348 HOT3D Aria and 26 HOT3D Quest3 clips. We bootstrap paired differences over recordings for 95\% intervals.}
\label{tab:califlow}
\StandardTable
\begin{adjustbox}{width=\linewidth}\begin{tabular*}{1.12\linewidth}{@{\extracolsep{\fill}}llcc@{}}
\toprule
(a) Observation model & Objective & 24k steps & 84k steps \\
\midrule
\multicolumn{2}{@{}l}{Gate + Whittaker only} & 27.9 & 27.9 \\
\midrule
i.i.d.\ Gaussian & flow & 28.2 & 27.3 \\
White only & flow & 27.5 & 27.0 \\
Trunc.-independent & flow & 27.9 & 27.8 \\
Calibrated & flow & \textbf{27.3} & 26.7 \\
Calibrated & regression & 27.6 & 27.2 \\
\midrule
\multicolumn{2}{@{}l}{\califlow{}, staged} & -- & \textbf{26.4} \\
\bottomrule
\end{tabular*}
\end{adjustbox}
\par\smallskip
\begin{adjustbox}{width=\linewidth}%
\begin{tabular*}{1.12\linewidth}{@{\extracolsep{\fill}}l ccc@{}}
\toprule
(b) Sampling & Aria & Quest3 & $\Delta$Aria [95\% CI] \\
\midrule
$\tau=0$, mean of draws & \textbf{27.38} & \textbf{26.82} & -- \\
8-step ODE, 16 draws & 27.55 & 26.89 & $+0.17$ [$-0.09, +0.38$] \\
8-step ODE, one draw & 28.18 & 27.08 & $\mathbf{+0.79}$ [$\mathbf{+0.40, +1.15}$] \\
\bottomrule
\end{tabular*}
\end{adjustbox}
\end{minipage}\hfill
\begin{minipage}[t]{0.485\textwidth}
\centering\small
\caption{\textbf{Filling gaps in HOT3D hand tracks.} On ground-truth tracks with estimated cameras, we hold smoothed endpoints fixed and replace linear interpolation with \califlow{} ($w=1$). At clip boundaries the baseline holds the nearest detection. Curved gaps are the subset of interior gaps where the true wrist path deviates at least 100\,mm from a straight line. We report unaligned camera-frame MPJPE (mm, $\downarrow$) on missing frames and paired differences with 95\% intervals over recordings.}
\label{tab:gaps}
\StandardTable
\renewcommand{\arraystretch}{1.326}
\begin{adjustbox}{width=\linewidth}
\begin{tabular*}{1.12\linewidth}{@{\extracolsep{\fill}}lrrr@{}}
\toprule
& Interior & Curved & Start or end \\
\midrule
\multicolumn{4}{@{}l}{\emph{Evaluation set}} \\
Gaps & 199 & 30 & 171 \\
Hand-frames & 5,139 & 1,294 & 5,241 \\
\midrule
\multicolumn{4}{@{}l}{\emph{MPJPE on missing frames (mm)}} \\
Baseline & 76.1 & 134.1 & 114.8 \\
\califlow{} & 69.7 & 106.2 & 91.3 \\
\midrule
\multicolumn{4}{@{}l}{\emph{Paired difference, \califlow{} $-$ baseline (mm)}} \\
Change & $-6.4$ & $-28.0$ & $-23.6$ \\
95\% CI & [$-12.6$, $-0.2$] & [$-43.0$, $-12.7$] & [$-35.9$, $-10.8$] \\
\bottomrule
\end{tabular*}
\end{adjustbox}
\end{minipage}
\end{table}

\begin{table}[!htbp]
\centering\small
\caption{\textbf{Observation simulator structure for \califlow{}.} Clean 3D hand trajectories are corrupted online per window and hand before forming context $c$ and linear-interpolation base $b$. Each channel $k$ injects $e_k(t) = m_k(t)\,\bigl(\beta_k + s^{\mathrm{ar}}_k z_k(t) + s^{\mathrm{w}}_k w_k(t)\bigr)$, combining a per-window bias $\beta_k$, unit-variance AR(1) state $z_k(t)$ ($\rho = 0.95$), and white noise $w_k(t)$, scaled by the truncation multiplier $m_k(t) = \ell + \ell_t a_k\,\eta(t)^{\gamma_k}$ as a function of the out-of-image joint fraction $\eta(t) \in [0,1]$ (with random window severity factors $\ell, \ell_t$ and positive channel exponents $a_k, \gamma_k$).}
\label{tab:sim_params}
\renewcommand{\arraystretch}{1.16}
\setlength{\tabcolsep}{4pt}
\begin{tabular}{@{}lp{0.73\textwidth}@{}}
\toprule
Component & Specification \\
\midrule
Error channels & Relative camera range (window bias + AR(1) + white) and camera-frame wrist offset, orientation, and 15-joint MANO articulation (AR(1) + white), decoded into 3D joints \\
Outliers \& scale & Rare heavy-tailed range/orientation spikes and per-window hand-scale perturbation \\
Missing frames & Truncation-proportional drop rate ($\propto \eta(t)$), contiguous out-of-view spans, and sporadic frame/window dropouts \\
Camera drift & Per-window metric scale jitter plus rotation and translation random walks prior to $C_0$ lifting \\
Visibility context & In-image joint fraction $+\,\mathcal{N}(0, 0.05^2)$ rounded to $1/21$ in training; at test time, projected fraction of predicted 21 camera-frame joints inside $[0,W){\times}[0,H)$ when observed ($o_t{=}1$), and $0$ when unobserved ($o_t{=}0$) \\
\bottomrule
\end{tabular}
\end{table}

\paragraph{Gap completion and post-processing.}
On ground-truth tracks for both hands, we compare Hampel gating with ungated \califlow{} ($\alpha=0.5$), each followed by Whittaker smoothing. We use 2,000 paired bootstrap resamples over recordings. With ground-truth cameras, the gain is 3.5\,mm for 2 to 5 visible joints. On the 199 interior gaps in \cref{tab:gaps}, \califlow{} reduces MPJPE from 76.1 to 69.7\,mm with fixed endpoints. It gains 28.0\,mm over interpolation on curved gaps and 23.6\,mm over holding the nearest observation at clip boundaries. Refining the endpoints as in \cref{fig:qual_califlow_corner} gives 70.6\,mm on the same interior gaps.

\Cref{tab:sim_params} details the online training simulator. At test time, a running-median Hampel filter marks isolated spikes in wrist position or orientation as missing. On observed frames ($w=\alpha$), we register $b + \alpha\hat{r}$ to MANO by rigid alignment at the median track shape, followed by Whittaker smoothing ($\|z - x\|_2^2 + \lambda\|D_2 z\|_2^2$). A second pass fills gaps with the full residual ($w=1$). Linearly ramped offsets anchor each completed segment to the available boundary detections.

\begin{table}[!htb]
\begin{minipage}[t]{0.47\textwidth}
\centering\small
\caption{\textbf{Camera-frame errors on HO-Cap.} We fit predictions to MANO and score the same egocentric test hands under identical ground-truth boxes, without temporal processing. We report wrist-relative MPJPE, Procrustes-aligned error (PA) and wrist translation error (RTE) in mm ($\downarrow$). Both SAM~3D Body and \ours{} are evaluated on HO-Cap without training on this dataset.}
\label{tab:single}
\StandardTable
\begin{tabular*}{\linewidth}{@{\extracolsep{\fill}}l ccc@{}}
\toprule
Method & MPJPE & PA & RTE \\
\midrule
HaMeR~\cite{pavlakos2024hamer} & 20.90 & 8.04 & 70.24 \\
WiLoR~\cite{potamias2025wilor} & 23.54 & 7.34 & 71.72 \\
SAM 3D Body~\cite{sam3dbody} & 17.01 & 6.45 & 47.35 \\
EgoHand~\cite{egohand} & 24.32 & 9.09 & 37.14 \\
\midrule
\ours{} & \textbf{16.04} & \textbf{6.42} & \textbf{29.99} \\
\bottomrule
\end{tabular*}
\end{minipage}\hfill
\begin{minipage}[t]{0.50\textwidth}
\centering\small
\caption{\textbf{One-second action trajectories.} Action MPJPE scores both hands over visible hand-frames in the initial camera frame of each 1\,s chunk (mm, $\downarrow$). We fill missing predictions by linear interpolation for baselines and with \califlow{} for \ours{}. A hand never detected in a clip defaults to a canonical pose in front of the camera. HandFlow uses our MegaSaM~\cite{li2025megasam} and MoGe-2~\cite{wang2025moge2} odometry. $^*$Excluded from ranking due to training overlap.}
\label{tab:action}
\StandardTable
\begin{tabular*}{\linewidth}{@{\extracolsep{\fill}}lcc@{}}
\toprule
Method & HOT3D Aria & HOT3D Quest3 \\
\midrule
HaWoR~\cite{zhang2025hawor} & 38.2 & 61.3 \\
HandFlow~\cite{handflow} & 23.2$^*$ & 78.0 \\
MINT~\cite{mint} & 72.3 & 105.9 \\
\midrule
\ours{}, full system & \textbf{16.5} & \textbf{22.9} \\
\bottomrule
\end{tabular*}
\end{minipage}
\end{table}

\paragraph{Additional camera benchmarks, coverage, and action evaluation.}
\Cref{tab:single} extends camera-frame evaluation to unseen HO-Cap, where \ours{} leads on every metric; on TACO~\cite{liu2024taco}, \ours{} lowers MPJPE over EgoHand~\cite{egohand} from 23.71 to 19.21\,mm, PA-MPJPE from 9.84 to 7.65\,mm, and RTE from 52.60 to 35.88\,mm while cutting median signed ray bias from roughly 40\,mm to at most 13\,mm. \Cref{tab:action,tab:coverage} report per-headset 1\,s Action MPJPE and bilateral coverage-aware metrics for the end-to-end evaluation, adding WiLoR~\cite{potamias2025wilor} and HandFlow~\cite{handflow}. Offline IoU tracklet linking with peak-confidence pruning and short-gap bridging raises HOT3D Aria hand recall from 0.905 (HaWoR's online tracker) to 0.966 before SAM~3.1 completion and 0.987 after completion (0.801 to 0.961 on HOT3D Quest3), remaining within 2 percentage points across detector thresholds from 0.05 to 0.20.

\begin{table}[!htbp]
\centering\small
\caption{\textbf{Coverage-aware camera-frame evaluation.} Both hands are scored in the camera frame (mm): FAcc ($\uparrow$) denotes frame-level hand-presence accuracy, and MPJPE-p / PA-p ($\downarrow$) denote root-relative / Procrustes-aligned MPJPE with missed hands penalized. HaWoR, WiLoR, and HandFlow use HaWoR detections; MINT and ACE-Ego-Hand use their native presence heads. MINT and our hand network did not train on ARCTIC. We omit HaWoR and \califlow{} there because their training included ARCTIC. $^*$Training overlap with evaluation recordings; $^\dagger$ARCTIC-trained; not ranked, as in \cref{tab:e2e}b.}
\label{tab:coverage}
\renewcommand{\arraystretch}{1.08}
\setlength{\tabcolsep}{5pt}
\adjustbox{max width=\linewidth}{\begin{tabular}{l ccc ccc ccc}
\toprule
& \multicolumn{3}{c}{HOT3D Aria} & \multicolumn{3}{c}{HOT3D Quest3} & \multicolumn{3}{c}{ARCTIC} \\
\cmidrule(lr){2-4}\cmidrule(lr){5-7}\cmidrule(lr){8-10}
Method & FAcc & MPJPE-p & PA-p & FAcc & MPJPE-p & PA-p & FAcc & MPJPE-p & PA-p \\
\midrule
HaWoR~\cite{zhang2025hawor} & .832 & 25.6 & 18.6 & .636 & 41.5 & 34.1 & -- & -- & -- \\
WiLoR~\cite{potamias2025wilor} & .832 & 28.1 & 18.9 & .636 & 58.9 & 34.7 & -- & -- & -- \\
HandFlow~\cite{handflow} & .832 & 22.5$^*$ & 17.4$^*$ & .636 & 46.3 & 34.1 & -- & -- & -- \\
MINT~\cite{mint} & .973 & 23.1 & 10.2 & .903 & 34.7 & 17.5 & .950 & 30.8 & 13.3 \\
ACE-Ego-Hand~\cite{aceegohand} & .942 & 22.4$^*$ & 9.62$^*$ & .883 & 29.6$^*$ & 17.9$^*$ & .986$^\dagger$ & 15.6$^\dagger$ & 8.89$^\dagger$ \\
\midrule
\ours{}, detector tracks & .940 & 11.7 & 8.99 & .811 & 21.7 & 19.2 & .934 & 21.8 & 13.3 \\
\ours{}, + SAM 3.1 fill & \textbf{.977} & \textbf{9.08} & \textbf{5.99} & \textbf{.926} & \textbf{14.1} & \textbf{11.1} & \textbf{.970} & \textbf{20.0} & \textbf{11.1} \\
\bottomrule
\end{tabular}}
\end{table}

\FloatBarrier
\section{Protocol, Training, and Runtime Details}
\label{sec:supp_protocol}
\label{sec:supp_data}
\label{sec:supp_hyper}

\subsection{Evaluation Protocol and Training Details}
\paragraph{Evaluation protocol and MANO fitting.}
Box-based methods share ground-truth boxes and intrinsics. We use rectified crops and also test native crops on HOT3D Aria, ARCTIC and OakInk2. WiLoR predicts orientation in the source camera frame, while HaMeR~\cite{pavlakos2024hamer} follows crop rotation. \ours{} retains the lowest RTE on hands recovered by all box-based methods.

Recomputing MINT's wrist positions with true intrinsics on its original detections gives 41.5\,mm RTE on HOT3D Aria, 39.8\,mm on H2O and 86.0\,mm on OakInk2. We score MRRPE when a method recovers both hands. With rectified crops for HaMeR and WiLoR, all seven methods recover both hands in 1,230 of the 1,302 ARCTIC frames shared by the box-based methods. On this subset SAM~3D Body scores 24.32\,mm and \ours{} scores 25.82\,mm.

Models predicting MHR~\cite{ferguson2025mhr} or SOMA-Hand~\cite{saito2026soma} surfaces (SAM~3D Body~\cite{sam3dbody}, EgoHand, and \ours{}) are fitted per frame to MANO~\cite{romero2017mano} for unified topology and joint angles. On all four datasets in \cref{tab:fit}, fitting lowers MPJPE for SAM~3D Body and EgoHand but raises it slightly for \ours{}. On H2O, fitting reduces EgoHand's error by 1.75\,mm and increases ours by 0.42\,mm. \ours{} achieves lower PA-MPJPE than SAM~3D Body on five of six camera-frame benchmarks. On HOT3D Aria, \ours{} also cuts HaWoR's acceleration error from 6.85 to 3.23\,m/s$^2$ and relative trajectory error from 2.73\% to 1.39\%.

\begin{table}[!htb]
\begin{minipage}[t]{0.485\textwidth}
\centering\small
\caption{\textbf{MANO fitting.} We score native surfaces using fixed vertex correspondences and the MANO joint regressor. Positive changes favor fitting. For SAM~3D Body (S3DB) and EgoHand (EgoH.), all 95\% recording-bootstrap intervals exclude zero.}
\label{tab:fit}
\StandardTable
\renewcommand{\arraystretch}{1.455}
\begin{tabular*}{\linewidth}{@{\extracolsep{\fill}}lrrr@{}}
\toprule
Dataset & S3DB & EgoH. & \ours{} \\
\midrule
\multicolumn{4}{@{}l}{\emph{Mean surface residual (mm)}} \\
HOT3D & 1.80 & 3.29 & 2.55 \\
H2O & 1.63 & 2.94 & 2.21 \\
OakInk2 & 1.70 & 3.24 & 2.21 \\
SHOW3D & 1.81 & 3.09 & 2.35 \\
\midrule
\multicolumn{4}{@{}l}{\emph{MPJPE, native $-$ fitted (mm)}} \\
HOT3D & $+1.52$ & $+3.09$ & $-0.08$ \\
H2O & $+1.51$ & $+1.75$ & $-0.42$ \\
OakInk2 & $+1.13$ & $+2.13$ & $-0.35$ \\
SHOW3D & $+0.75$ & $+1.47$ & $-0.77$ \\
\bottomrule
\end{tabular*}
\end{minipage}\hfill
\begin{minipage}[t]{0.485\textwidth}
\centering\small
\caption{\textbf{Training clips, sample counts and stages.} Truncated hands have complete 3D targets. When used in Stages~1 and~2, they use visible-part boxes. Stage~3 pairs these with full-joint boxes. HInt provides 2D keypoints. \califlow{} samples are video frames.}
\label{tab:train_data}
\StandardTable
\begin{tabular*}{\linewidth}{@{\extracolsep{\fill}}l r r c@{}}
\toprule
Source & Clips & Samples & Stages \\
\midrule
\multicolumn{4}{@{}l}{\emph{Hand network} (crops, three stages)} \\
HOT3D Aria train & 1,167 & 95,743 & 1--3 \\
HOT3D Quest3 train & 1,047 & 57,258 & 1--3 \\
Gen-HumanEgo & 194 & 11,087 & 1--3 \\
HOT3D Aria truncated & 830 & 7,787 & 1--3 \\
HOT3D Quest3 truncated & 461 & 2,094 & 1--3 \\
Gen-HumanEgo truncated & 136 & 1,392 & 3 \\
HInt~\cite{pavlakos2024hamer} (2D only) & -- & 12,446 & 2--3 \\
\midrule
\multicolumn{4}{@{}l}{\emph{\califlow{}} (frames, four stages)} \\
HOT3D Aria train & 1,167 & 175,050 & 1--4 \\
HOT3D Quest3 train & 1,047 & 157,050 & 1--4 \\
ARCTIC~\cite{fan2023arctic} & 267 & 192,390 & 1--4 \\
Gen-HumanEgo & 604 & 90,600 & 2--4 \\
TACO~\cite{liu2024taco} & 2,195 & 342,948 & 3--4 \\
GigaHands~\cite{fu2025gigahands} & 12,163 & 3,104,048 & 4 \\
\bottomrule
\end{tabular*}
\end{minipage}
\end{table}

\paragraph{Training datasets and stage schedules.}
\Cref{tab:train_data} lists the data and schedules for each stage. We train the hand network on HOT3D and public Gen-HumanEgo~\cite{genhumanego}, excluding all HOT3D evaluation recordings. Stage~1 uses synthetic cuts and single-box supervision with complete 3D targets, including naturally truncated HOT3D hands. Stage~2 adds 2D unit-ray supervision from HInt~\cite{pavlakos2024hamer}. Stage~3 uses \twinbox{} to pair visible-part and full-joint crops on naturally truncated hands. \califlow{} trains in four progressive stages on HOT3D and ARCTIC~\cite{fan2023arctic}, successively adding Gen-HumanEgo, TACO, and GigaHands~\cite{fu2025gigahands}. Non-unit loss weights are $\lambda_{\text{abs}}=0.5$ in \cref{eq:lhand} and $\lambda_j=\lambda_v=20$ in \cref{eq:lprior}.

\subsection{Runtime, Efficiency, and Student Models}
\label{sec:supp_runtime}

\begin{table}[!htbp]
\centering\small
\caption{\textbf{Per-frame hand reconstruction runtime and token-normalized efficiency on one NVIDIA H20 GPU.} Steady-state bimanual runtime in \emph{ms/frm} ($\downarrow$) at batch size 32 following EgoHand~\cite{egohand}. \emph{Tok./frm}: bimanual spatial patch tokens per frame, $2N_{\text{sp}}$. \emph{ms/1k tok} ($\downarrow$): runtime per $1{,}000$ spatial tokens. Bold: best, underline: second. $^\S$Active hand-branch parameters out of $1{,}285$\,M in the full SAM~3D Body~\cite{sam3dbody} checkpoint.}
\label{tab:efficiency}
\renewcommand{\arraystretch}{1.02}
\setlength{\tabcolsep}{6pt}
\begin{tabular*}{\linewidth}{@{\extracolsep{\fill}}l c r r r r@{}}
\toprule
Method & Crop & Params (M) & Tok./frm & ms/frm ($\downarrow$) & ms/1k tok ($\downarrow$) \\
\midrule
WiLoR~\cite{potamias2025wilor} (rect.) & $256{\times}192$ & 641 & 384 & 23.75 & 61.84 \\
HaWoR~\cite{zhang2025hawor} & $256{\times}192$ & 693 & 384 & 25.01 & 65.12 \\
EgoHand~\cite{egohand} & $256{\times}256$ & 888 & 512 & 17.76 & 34.69 \\
\midrule
\ours{} & $512{\times}512$ & 885$^\S$ & 2,048 & 19.87 & 9.70 \\
\midrule
\multicolumn{6}{@{}l}{\emph{Distilled student models}} \\
\ours{}-Lite-L & $336{\times}336$ & 306 & 1,152 & \underline{9.85} & \underline{8.55} \\
\ours{}-Lite-B & $336{\times}336$ & 88 & 1,152 & \textbf{4.39} & \textbf{3.81} \\
\bottomrule
\end{tabular*}
\end{table}

\begin{table}[!htb]
\centering\small
\caption{\textbf{Camera-frame evaluation across 21 metrics and H20 runtime for \ours{}, \ours{}-Lite-L, and \ours{}-Lite-B.} All methods share identical ground-truth boxes, true intrinsics $K$, rectified crops, and hand support across 142,297 hands as in \cref{tab:main}, without temporal post-processing; errors are in mm ($\downarrow$), with bold best and underline second; $^\dagger$in-domain shared subjects for WiLoR, HaWoR, and \ours{}; $^\ddagger$seen in training by WiLoR and HaWoR only.}
\label{tab:students_tab1}
\renewcommand{\arraystretch}{0.98}
\setlength{\tabcolsep}{2.4pt}
\resizebox{\linewidth}{!}{%
\begin{tabular}{l cccc cccc cccc cccc ccccc r}
\toprule
& \multicolumn{4}{c}{HOT3D Aria$^\dagger$} & \multicolumn{4}{c}{ARCTIC$^\ddagger$} & \multicolumn{4}{c}{H2O (unseen)} & \multicolumn{4}{c}{OakInk2 (unseen)} & \multicolumn{5}{c}{SHOW3D (unseen)} & H20 ($\downarrow$) \\
\cmidrule(lr){2-5}\cmidrule(lr){6-9}\cmidrule(lr){10-13}\cmidrule(lr){14-17}\cmidrule(lr){18-22}\cmidrule(lr){23-23}
Method & MPJPE & PA & RTE & MRRPE & MPJPE & PA & RTE & MRRPE & MPJPE & PA & RTE & MRRPE & MPJPE & PA & RTE & MRRPE & MPJPE & PA & RTE & MRRPE & Trunc. & ms/frm \\
\midrule
WiLoR~\cite{potamias2025wilor} (rect.) & 36.15 & 6.38 & 50.28 & 48.95 & 26.74 & \textbf{6.65}$^\ddagger$ & 40.05 & 54.65 & 12.13 & \textbf{5.16} & 22.87 & 30.94 & 22.00 & 7.73 & 75.55 & 54.02 & 15.66 & 7.34 & 37.57 & 39.88 & 101.27 & 23.75 \\
HaWoR~\cite{zhang2025hawor} & 9.56 & 5.61 & 11.58 & 16.89 & 25.73 & \underline{7.76}$^\ddagger$ & 34.14 & 46.08 & 14.82 & 6.35 & 34.99 & 44.83 & 21.27 & 8.47 & 50.24 & 51.22 & 17.42 & 7.49 & 31.48 & 35.34 & 60.38 & 25.01 \\
EgoHand~\cite{egohand} & 18.48 & 8.24 & 36.74 & 41.12 & \textbf{17.22} & 8.16 & 46.44 & 36.25 & 10.95 & 5.45 & 16.82 & 18.68 & \underline{14.68} & 7.56 & 52.62 & 36.04 & 15.17 & 7.58 & 22.85 & 26.25 & 82.75 & 17.76 \\
\midrule
\ours{} & \textbf{7.47} & \underline{4.46} & \underline{9.09} & \underline{12.68} & 19.19 & 8.30 & \underline{21.48} & \textbf{28.02} & \underline{9.87} & 5.66 & \textbf{13.08} & 16.33 & \textbf{14.36} & 7.63 & \underline{41.74} & \underline{33.07} & 14.34 & 7.28 & \textbf{14.67} & \textbf{17.64} & \textbf{49.38} & 19.87 \\
\midrule
\multicolumn{23}{l}{\emph{Distilled student models}} \\
\ours{}-Lite-L & \underline{7.81} & \textbf{3.97} & \textbf{8.40} & \textbf{12.66} & \underline{17.48} & 8.83 & \textbf{20.26} & \underline{28.31} & \textbf{9.66} & \underline{5.38} & \underline{13.31} & \textbf{13.51} & 15.73 & \textbf{7.34} & \textbf{40.53} & \textbf{32.28} & \textbf{13.57} & \textbf{7.10} & \underline{17.08} & \underline{21.07} & \underline{53.99} & \underline{9.85} \\
\ours{}-Lite-B & 9.10 & 4.68 & 10.73 & 16.04 & 18.42 & 9.00 & 24.83 & 33.12 & 9.93 & 5.44 & 14.19 & \underline{14.61} & 15.74 & \underline{7.44} & 41.84 & 34.69 & \underline{13.81} & \underline{7.25} & 18.82 & 22.97 & 69.34 & \textbf{4.39} \\
\bottomrule
\end{tabular}}
\end{table}

\paragraph{Throughput.}
\Cref{tab:efficiency} reports the steady-state throughput of the hand network for two hands per frame on one NVIDIA H20 GPU at batch size 32.

At $512{\times}512$ resolution, \ours{} processes 2,048 spatial tokens per frame in 19.87\,ms with six geometry-feedback decoder layers. This is four times the token count of EgoHand and $5.3\times$ that of WiLoR or HaWoR. Normalizing by token count gives 9.70\,ms per 1,000 tokens for \ours{}, compared with 34.69\,ms for EgoHand and more than 61\,ms for WiLoR and HaWoR.

\paragraph{Distilled hand networks.}
Our $336{\times}336$ DINOv2~\cite{oquab2024dinov2} students predict MANO parameters with a three-iteration MLP. \ours{}-Lite-L (ViT-L/14, 306\,M parameters) takes 9.85\,ms per bimanual frame and \ours{}-Lite-B (ViT-B/14, 88\,M) takes 4.39\,ms.
Both use the teacher hand network's training sources, Egocentric-10K and Open-AoE~\cite{openaoe} crops pseudo-labeled by \ours{}, and dual-view 3D pairs from InterHand2.6M~\cite{moon2020interhand26m}. Frozen EgoHand supplies wrist-relative articulation targets. We hold out ARCTIC, H2O, OakInk2 and SHOW3D.

\Cref{tab:students_tab1} shows that \ours{}-Lite-L comes within 0.1\,mm of the teacher's mean RTE on these four benchmarks at twice the throughput. \ours{}-Lite-B outperforms EgoHand on 18 of 21 metrics. The teacher retains the lowest wrist error on truncated SHOW3D hands (49.38\,mm).

\FloatBarrier
\section{Representative Visualizations and Case Studies}
\label{sec:supp_qual}
\label{sec:supp_cases}
\label{sec:supp_ego}

\paragraph{Synthetic borders.}
The 36 frames in \cref{fig:gallery} come from distinct recordings. Each frame uses a single straight cut, shared by both hands in the ten bimanual examples. We selected the 46 hand reconstructions for agreement with the original image, including the outline and fingertips beyond the cut. \Cref{fig:trunc_curve} separately measures wrist error as visibility decreases.

\paragraph{Box construction.}
We obtained visible-part boxes from dataset annotations for 17 frames and from full-frame estimates for the other 19. We then masked the pixels beyond each cut before running the hand network. Those pixels reappear at reduced opacity for comparison. Because box selection can use the original frame, the gallery cannot measure end-to-end detection performance.

\paragraph{Image sources.}
Nine examples come from Open-AoE~\cite{openaoe}, five from \href{https://epic-kitchens.github.io/2020-100.html}{EPIC-KITCHENS-100} (University of Bristol, \href{https://creativecommons.org/licenses/by-nc/4.0/}{CC BY-NC 4.0}) and four from Gen-HumanEgo~\cite{genhumanego}. HOT3D~\cite{banerjee2025hot3d}, SHOW3D~\cite{rim2026show3d} and \href{https://huggingface.co/datasets/builddotai/Egocentric-10K}{Egocentric-10K} (Build AI) contribute three frames each. Two examples come from \href{https://huggingface.co/datasets/eidon-ai/tracker-pov}{Eidon Tracker POV} (Eidon AI, \href{https://creativecommons.org/licenses/by/4.0/}{CC BY 4.0}) and two are rendered views from Re:InterHand~\cite{moon2023reinterhand}. OakInk2~\cite{zhan2024oakink2}, H2O~\cite{kwon2021h2o}, TACO~\cite{liu2024taco}, ARCTIC~\cite{fan2023arctic} and HO-Cap~\cite{wang2025hocap} contribute one frame each.

\paragraph{Crop comparisons.}
In \cref{fig:teaser}a, each row uses one crop of the same frame. Both rows share the 3D viewpoint, scale and ground-truth wrist position. Panel~(b) shows three examples each from OakInk2 and HO-Cap, all from distinct sequences. We chose cases with close image alignment and clear differences in 3D placement. The two means summarize just these six cases.

\begin{figure}[!htbp]
\centering
\includegraphics[width=\linewidth]{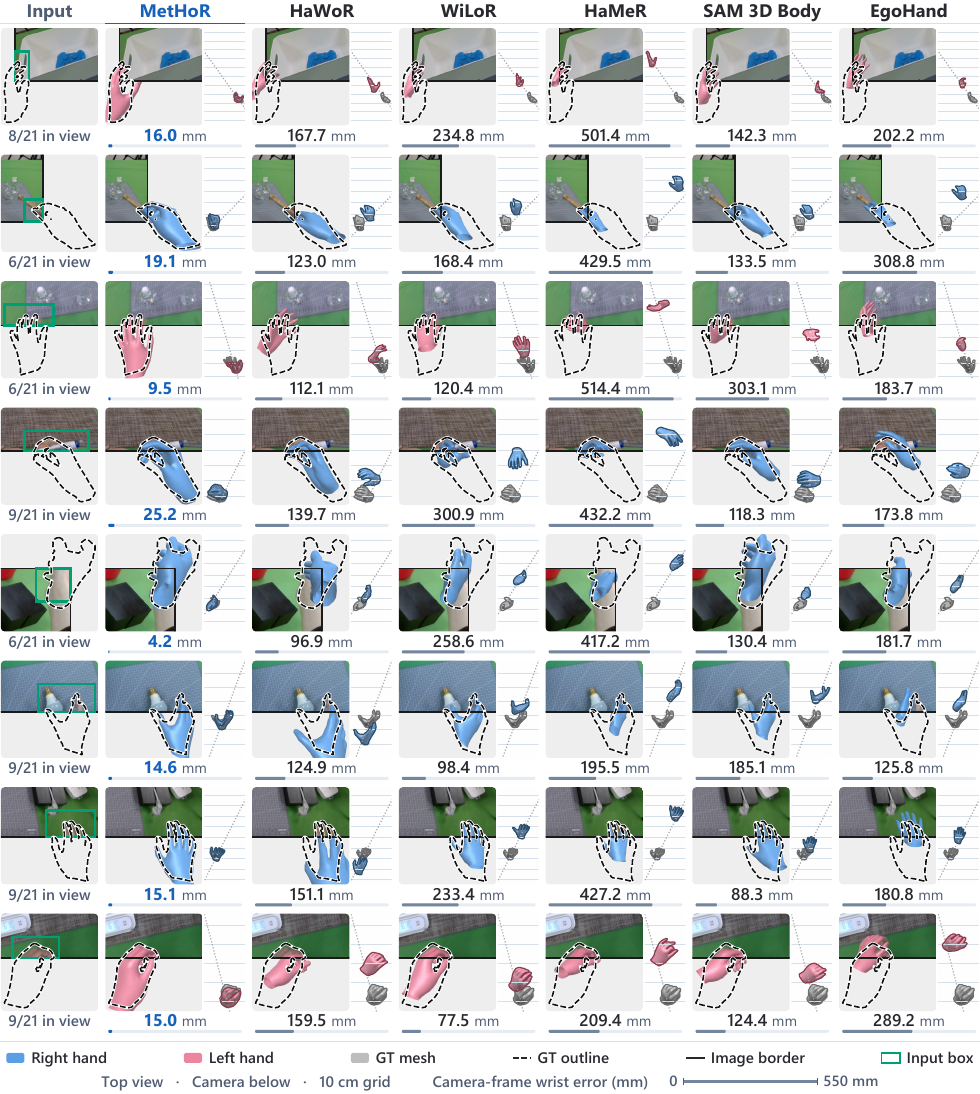}
\caption{\textbf{Severe truncation on unseen OakInk2.} We selected eight frames with fewer than half of the joints visible, wrist error below 3\,cm for \ours{} and a large advantage over each baseline. Box-based models share ground-truth boxes and intrinsics. HaWoR uses ground-truth tracks. Across the entire truncated subset, mean wrist errors are 68.5\,mm for \ours{}, 80.2\,mm for HaWoR, 133.1\,mm for WiLoR, 155.9\,mm for EgoHand, 259.1\,mm for SAM~3D Body and 314.0\,mm for HaMeR.}
\label{fig:supp_border_oakink2}
\end{figure}

\begin{figure}[p]
\centering
\includegraphics[width=\linewidth]{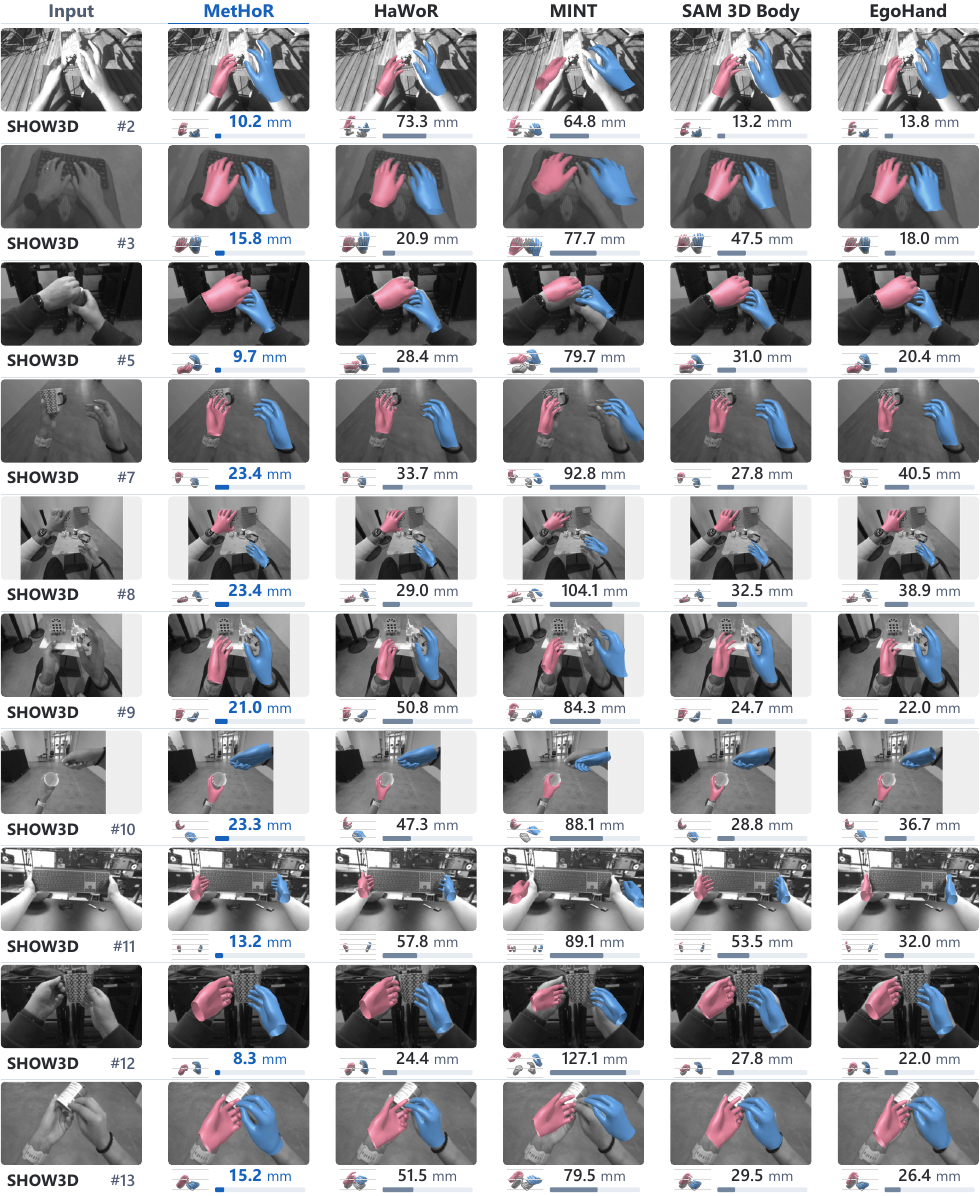}
\caption{\textbf{Bimanual placement on unseen SHOW3D.} We extend \cref{fig:qual_grid} with ten more frames drawn in a fixed random order from cases where \ours{} has the lowest mean wrist error over both hands. Bars share a 150\,mm scale. Across 876 frames with average baseline error at or above the median, \ours{} ranks first on 67.8\%. Median errors are 14.5\,mm for \ours{}, 24.4\,mm for EgoHand, 25.9\,mm for SAM~3D Body, 38.1\,mm for HaWoR and 84.7\,mm for MINT.}
\label{fig:supp_grid_show3d}
\end{figure}

\paragraph{Unseen domains and rapid head motion.}
\Cref{fig:supp_box_real} compares two crops of each hand. In \cref{fig:case_world3d}, \ours{} and HaWoR use ground-truth tracks and their own camera estimates. MINT runs without boxes. Each method uses one $\mathrm{Sim}(3)$ to align both hands over the first two frames. \Cref{fig:supp_border_oakink2,fig:supp_grid_show3d} show severe truncation on OakInk2 and bimanual examples on SHOW3D.

\begin{figure}[!htbp]
\centering
\includegraphics[width=\linewidth]{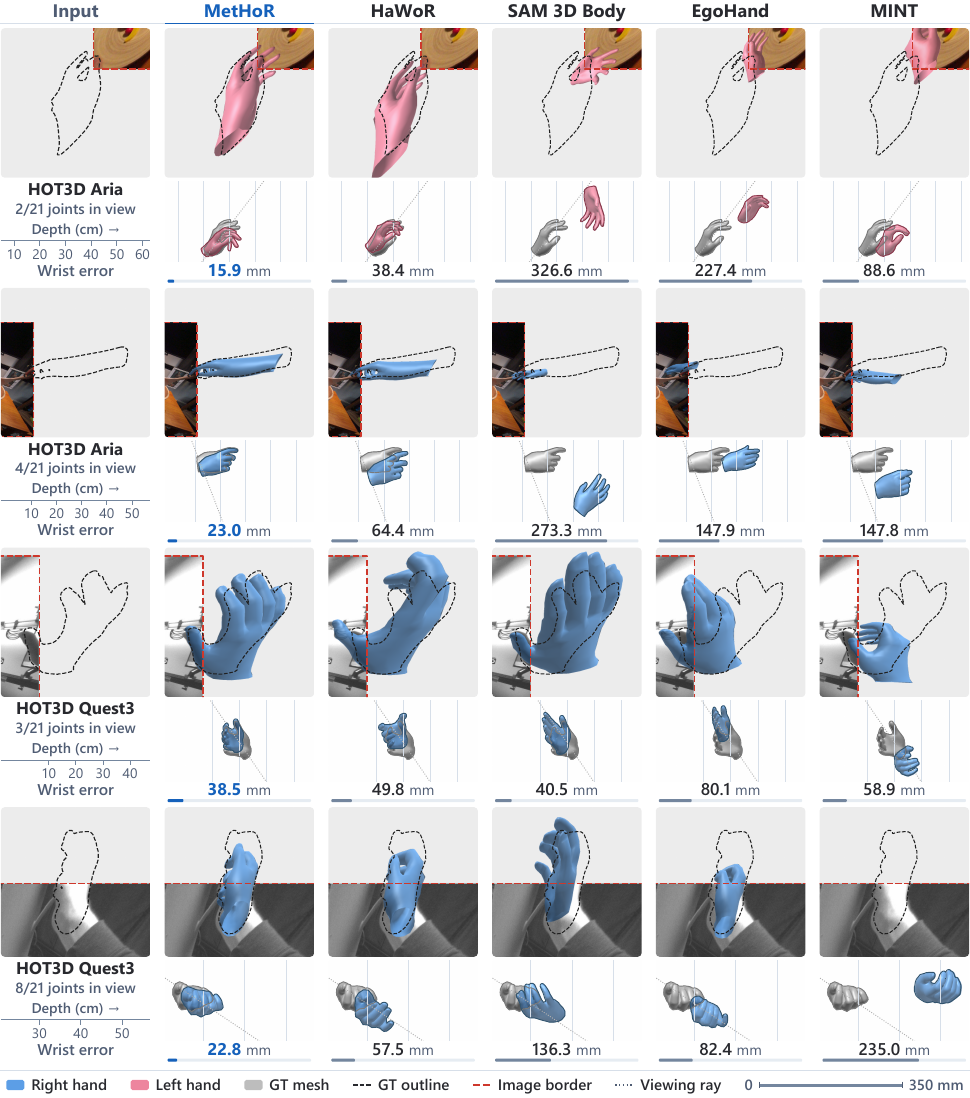}
\caption{\textbf{Wrist placement beyond the image border.} Red dashes mark the image boundary. The top views use a 10\,cm grid with the camera on the left. We select examples from the highest quartile of median baseline error where \ours{} has the smallest wrist error, following \cref{fig:qual_border}. Across hands with 2 to 10 visible joints, median errors in method order are 19.1, 21.7, 89.0, 102.7 and 81.0\,mm on HOT3D Aria and 22.8, 41.6, 27.9, 34.7 and 85.9\,mm on HOT3D Quest3.}
\label{fig:case_trunc}
\end{figure}

\begin{figure}[!htbp]
\centering
\includegraphics[width=\linewidth]{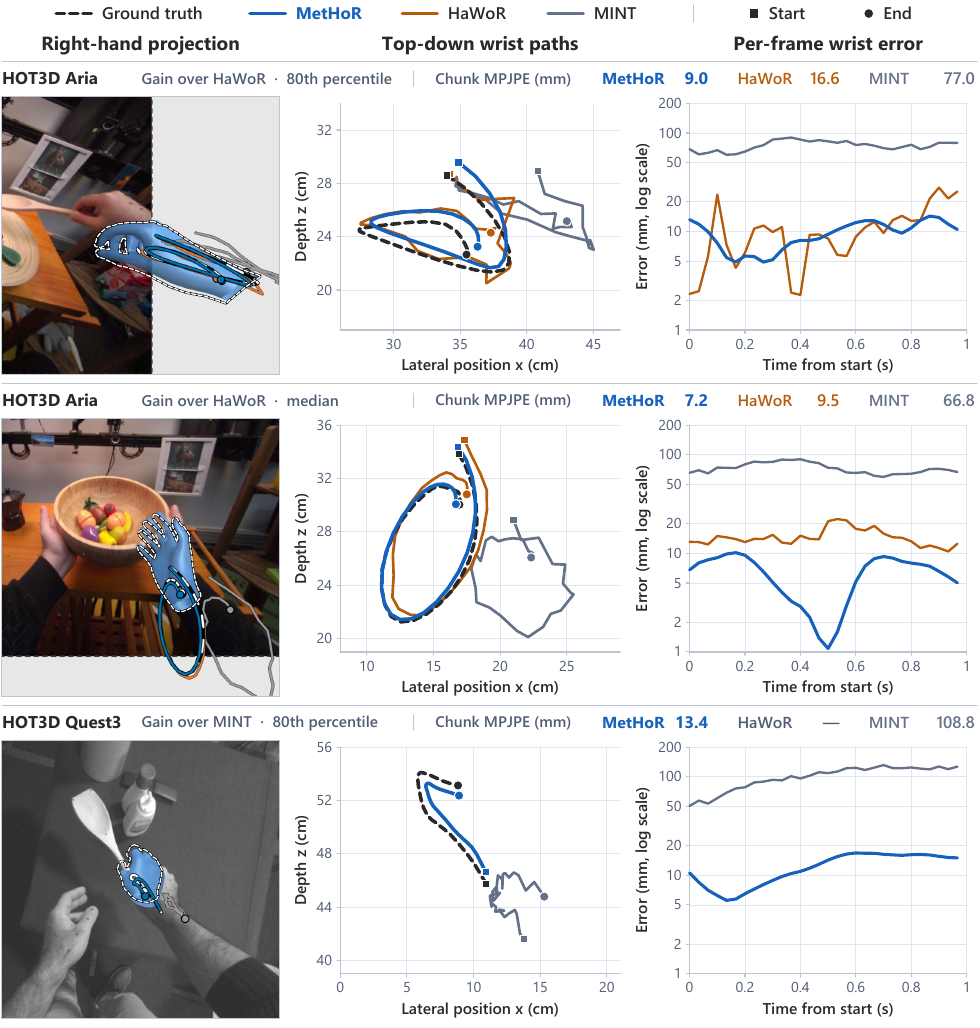}
\caption{\textbf{One second of reconstructed motion in the initial camera frame.} Overlays show wrist paths and the final \ours{} mesh against the ground-truth outline. Curves track wrist error. Chunk MPJPE measures all 21 joints with each method's estimated camera trajectory and no alignment. On HOT3D Aria, median chunk MPJPE with ground-truth tracks is 11.8\,mm for \ours{} and 14.1\,mm for HaWoR. MINT uses its own detections and reaches 71.0\,mm. On HOT3D Quest3 the medians are 10.9\,mm for \ours{} and 67.3\,mm for MINT. \Cref{tab:action} compares end-to-end systems.}
\label{fig:case_action}
\end{figure}

\paragraph{Visibility, detection and motion.}
The first example in \cref{fig:case_trunc} shows a wrist error of 15.9\,mm with only two joints in view. To examine how often the system places the wrist correctly, \cref{fig:case_barcode} includes every frame of all 26 HOT3D Quest3 clips. \Cref{fig:case_situ} separates the effect of missed detections from the accuracy of wrist positions when a prediction is available. \Cref{fig:case_action} evaluates reconstructed one-second trajectories in the camera frame at the start of each chunk.

\begin{figure}[!htbp]
\centering
\includegraphics[width=\linewidth]{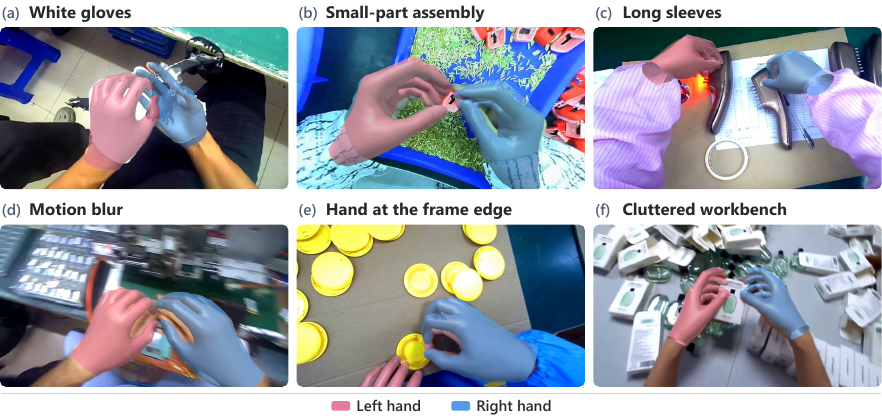}
\caption{\textbf{Bimanual reconstruction on Egocentric-10K factory footage.} We chose one frame from each of six clips where the projected meshes closely follow the visible fingers. Both hands are detected in each frame and the eight frames on either side. The full model was trained without these data. The clips have no 3D ground truth.}
\label{fig:case_gallery}
\end{figure}

\begin{figure}[!htbp]
\centering
\includegraphics[width=\linewidth]{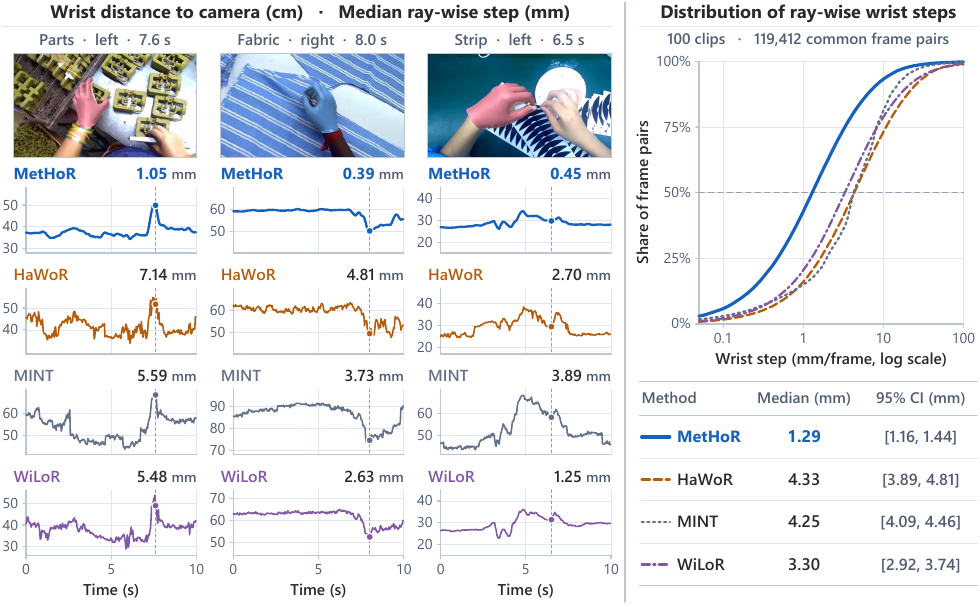}
\caption{\textbf{Frame-to-frame changes in wrist range on factory footage.} The three selected 10\,s windows show clear hand motion, continuous tracking by all four methods and a large stability advantage for \ours{}. Each trace spans 30\,cm vertically. Dots mark the pictured frame. Numbers give the median absolute wrist step along the viewing ray. WiLoR uses HaWoR boxes. Across 119,412 frame pairs shared by all methods in 100 clips, the median for \ours{} is 1.29\,mm (95\% clip-bootstrap interval $[1.16,1.44]$\,mm). It ranks first in 603 of 608 eligible windows. The step includes real motion and cannot establish depth accuracy.}
\label{fig:case_ego_jitter}
\end{figure}

\paragraph{Factory footage without 3D ground truth.}
We evaluate the full model on 100 Egocentric-10K factory clips from 59 sites, screened for gloves, clutter and motion blur by a vision-language model. We exclude the students because they trained on Egocentric-10K crops. \Cref{fig:case_gallery} shows selected projections. The median absolute wrist step along the viewing ray is 1.3\,mm for \ours{} and at least 3.3\,mm for each baseline (\cref{fig:case_ego_jitter}). Real motion contributes to this measure.

\begin{figure}[p]
\centering
\captionsetup{skip=4pt}
\input{fig/supp_box_real}
\par\vspace{10pt}
\input{fig/case_world3d}
\end{figure}

\begin{figure}[p]
\centering
\input{fig/case_barcode}
\par\vspace{13pt}
\input{fig/case_situ}
\par\vspace{10pt}
\begin{minipage}{\linewidth}
\textbf{Detection and wrist placement.}
On HOT3D Quest3, \ours{} and MINT detect 91.9\% and 90.2\% of visible hands, respectively. Their recall differs by only 1.7 percentage points, yet the fraction of visible hands with wrist error below 5\,cm differs by 45.7 points. Pooling both HOT3D splits, truncation affects both stages of our system. Recall falls from 98.7\% for fully visible hands to 60.9\% for truncated hands. Among available predictions, median wrist error rises from 6.0 to 23.6\,mm.
\end{minipage}
\end{figure}

\end{document}